\documentclass[10pt]{article}
\ifdefined\pdfsuppressptexinfo
\fi
\usepackage[preprint]{tmlr}
\usepackage{amsmath,amsfonts,bm}

\def\eqref#1{equation~\ref{#1}}

\def\1{\bm{1}}

\DeclareMathAlphabet{\mathsfit}{\encodingdefault}{\sfdefault}{m}{sl}
\SetMathAlphabet{\mathsfit}{bold}{\encodingdefault}{\sfdefault}{bx}{n}

\usepackage[utf8]{inputenc}
\usepackage{hyperref}
\usepackage{url}
\usepackage{subcaption}
\usepackage{graphicx}
\usepackage{booktabs}
\usepackage{multirow}
\usepackage{amsfonts}
\usepackage{nicefrac}
\usepackage{microtype}
\usepackage{xcolor}
\usepackage{amsthm}

\title{Bridging Perceptual and Analytic Dynamics via\\
Function Alignment}
\author{Yuxuan Wu$^{\flat}$
\quad Gus Xia$^{\flat\sharp}$\\[\baselineskip]
$^{\flat}$ Mohamed bin Zayed University of
Artificial Intelligence \\
$^{\sharp}$ New York University
}

\begin{document}

\maketitle

\begin{abstract}
Human modeling of complex processes often involves multiple representations that capture different aspects of the same underlying reality. Information available in one representation can help us predict how another will evolve. Many approaches exploit this relationship by mapping the representations into a shared space and predicting their evolution with a single model. Yet the predictive functions best suited to these representations may differ considerably in their structure and inductive biases. We study how to preserve these functions while sharing information across representations. We consider two temporally paired representations of a physical process: high-dimensional \emph{perceptual observations} and \emph{analytic states} that capture physical regularities. We learn the perceptual dynamics from data and specify the analytic dynamics through explicit rules. We propose bidirectional \emph{function alignment}, coupling the two predictors through independently trained adapters. Each adapter allows one predictor to use the other's history to correct errors it would otherwise make in isolation. Given an initial sequence of paired observations and states, the two predictors generate their respective trajectories without further observations. Each prediction then becomes part of the history on which both predictors rely. We analyze when a shared feature space constrains joint prediction and how errors propagate through this feedback loop. Across four settings ranging from controlled simulations to real-world storm nowcasting, the aligned predictors achieve lower mean and final-step errors in both domains than two unified baselines. By disabling each direction in turn, we show that a predictor can benefit from the corrections it supplies. We call for a broader view of multimodal alignment that encompasses both the representations of a process and the functions that predict its evolution.
\end{abstract}

\section{Introduction}
\label{introduction}

Humans reason about the world through multiple levels of abstraction. The same underlying reality can be perceived, described, and predicted using different representations, ranging from low-level sensory patterns to high-level analytic structures \citep{fodor1975language}. These representations typically exhibit distinct predictive dynamics and serve different functional roles. For example, perceptual representations tend to capture rich and high-dimensional information to model short-range context dependencies in observations, whereas more abstract or analytic representations often trade perceptual detail for compact structure, focusing on longer-range temporal dependencies and more general regularities \citep{kahneman2011thinking, lecun2022path, bennis2025semantic}. These heterogeneous and often complementary functions of intelligence, sometimes referred to as \textit{mode-1} and \textit{mode-2}, coexist and interact in human cognition---reflecting the interplay between \textbf{sensation} and \textbf{reasoning} that enables flexible and robust understanding and generation across diverse scenarios.

In contrast, most contemporary artificial intelligence systems adopt a unified modeling paradigm for predictive dynamics. Transformer-based architectures have become a dominant framework in multimodal generative modeling across domains such as video, audio and text. To integrate these distinct sources of information, many approaches rely on fusion or alignment mechanisms at the \emph{representational} level, where inputs from different modalities or abstraction levels are embedded into compatible forms of representation and processed by a single autoregressive backbone \citep{liu2023visual, wang2023neural, lu2024unified, zhou2025unialign}. Despite its empirical success in conditional generation, this approach can impose a structural trade-off. When one modality serves only as a fixed condition, the model need not predict how that modality evolves. When the model generates both modalities, a single predictive process must accommodate their distinct inductive biases. The difference matters when neither modality is observed beyond an initial prompt and the model must generate both sequences over an extended horizon.

Inspired by the function alignment framework \citep{xia2025function}, we propose that aligning heterogeneous representations at the function level---while preserving their individual dynamics---can improve long-horizon prediction of both. We consider the setting where two temporally paired representations of the same underlying process follow distinct autoregressive dynamics. Specifically, we study the interaction between a \textbf{\textit{perceptual}} dynamic process implemented by an autoregressive neural network operating directly on high-dimensional perceptual observations, and an \textbf{\textit{analytic}} dynamic process defined over a state space that captures underlying physical regularities---two predictive functions mirroring the duality of \textit{mode-1} and \textit{mode-2} in human cognition. Their complementary roles suggest that each process can help correct errors the other would make in isolation.

\begin{figure}[t]
    \centering
    \begin{subfigure}[b]{0.32\linewidth}
        \centering
        \includegraphics[width=0.77\linewidth]{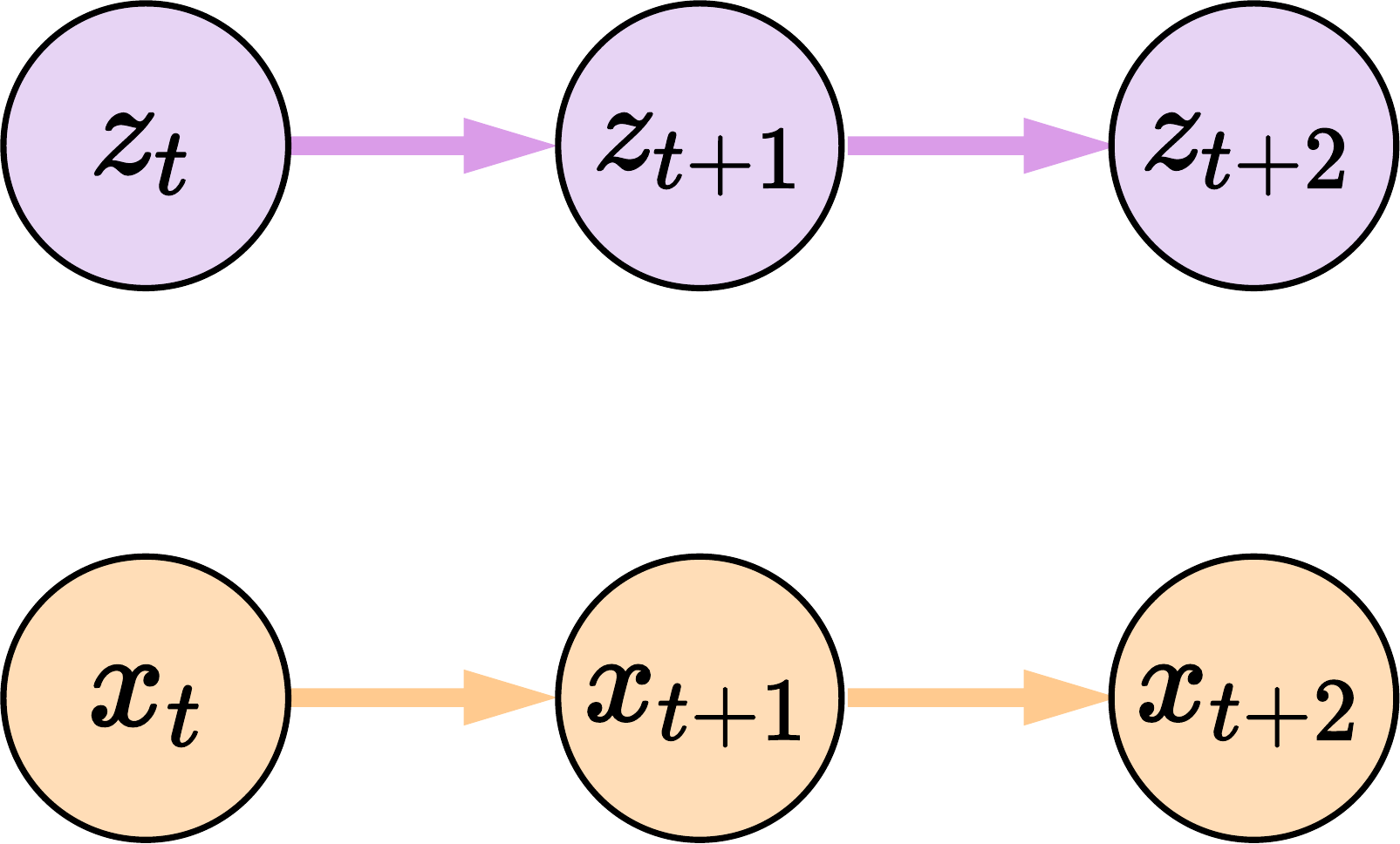}
        \caption{Standalone dynamics}
        \label{fig:teaser-standalone}
    \end{subfigure}
    \hfill
    \begin{subfigure}[b]{0.32\linewidth}
        \centering
        \includegraphics[width=0.77\linewidth]{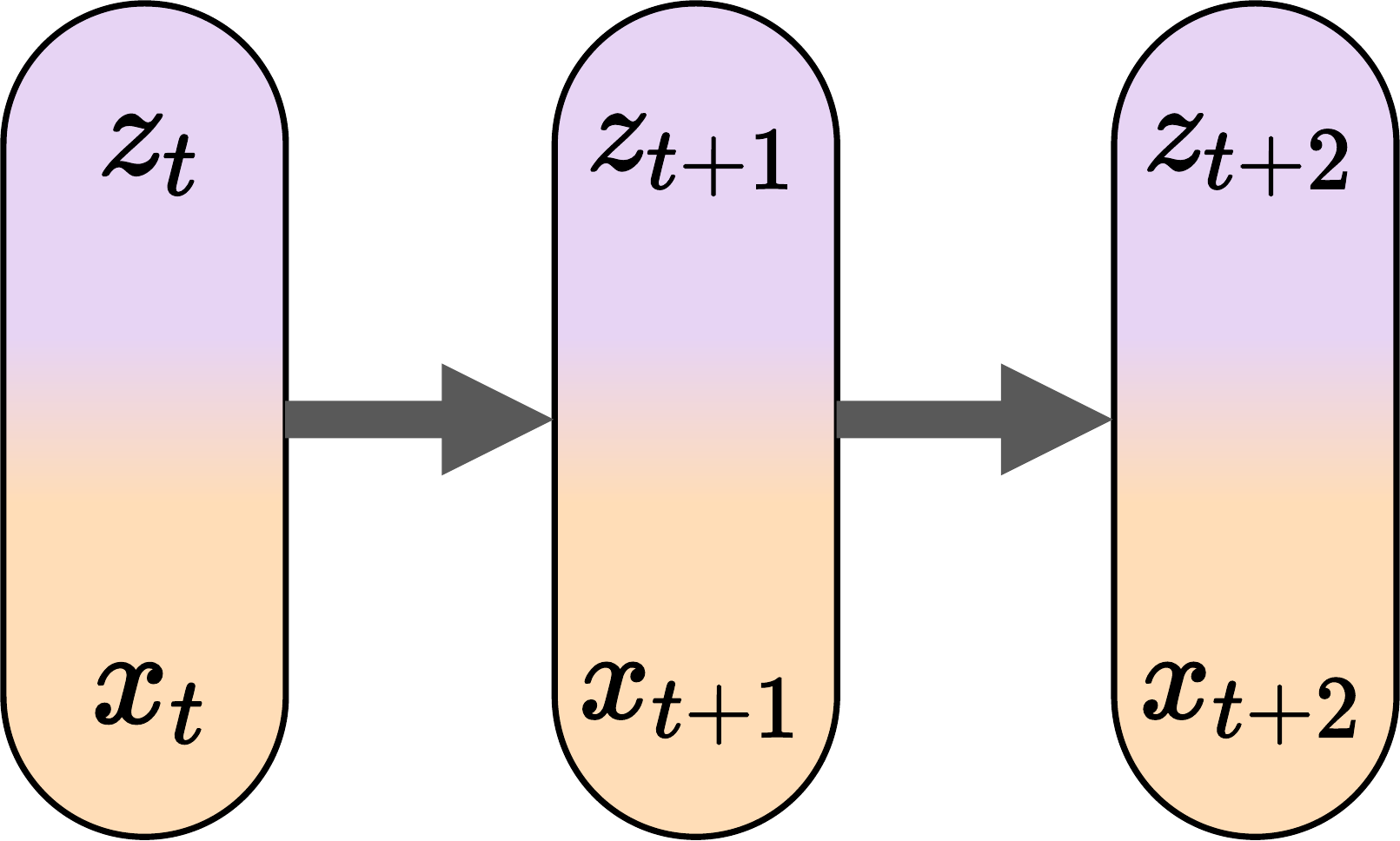}
        \caption{Unified dynamics}
        \label{fig:teaser-flat}
    \end{subfigure}
    \hfill
    \begin{subfigure}[b]{0.32\linewidth}
        \centering
        \includegraphics[width=0.77\linewidth]{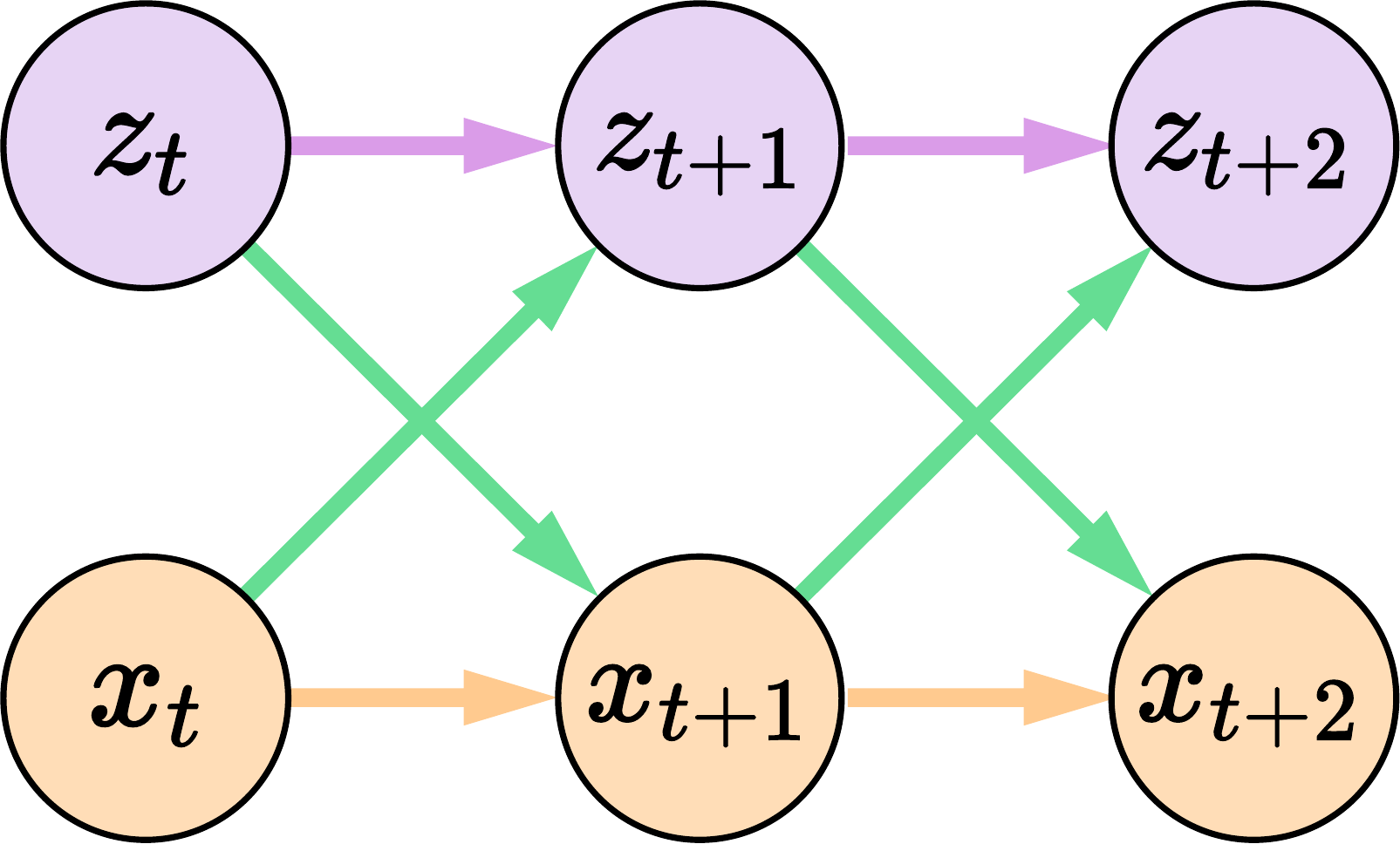}
        \caption{Function alignment}
        \label{fig:teaser-fa}
    \end{subfigure}

    \caption{Organization of predictive dynamics across two representations ($\boldsymbol{x}$ and $\boldsymbol{z}$) of the same underlying reality. (a) Standalone dynamics evolve independently. (b) Unified modeling combines $\boldsymbol{x}$ and $\boldsymbol{z}$ into a single autoregressive state transition. (c) Function alignment preserves individual dynamics while enabling bidirectional adaptation (green arrows).}
    \label{fig:teaser}
\end{figure}

As shown in Figure~\ref{fig:teaser-fa}, by introducing bidirectional adaptation while keeping each autoregressive function intact, the two dynamics are allowed to co-evolve over time, exchanging corrective cues while retaining their respective functional strengths. We evaluate this hypothesis in four physical prediction settings. Specifically, we first study how perceptual and analytic dynamics complement each other in two controlled systems: a wind-affected bouncing ball (WBB) and a double pendulum (DP). We then investigate whether the same principle extends to multi-object collisions (CLEVRER) and real-world storm nowcasting (SEVIR). Across all four settings, we find that function alignment improves long-horizon prediction in both perceptual and analytic domains over baselines that unify the two dynamics within a single model. Our contributions are:
\begin{itemize}
   \item We study function alignment as an alternative to unified modeling for temporally paired representations. We show that a predictive process can benefit from the very corrections it provides to another process through their bidirectional interaction.
   \item We present a concrete instantiation of bidirectional function alignment between learned perceptual dynamics and rule-based analytic dynamics, preserving their individual autoregressive functions despite their fundamentally different computational structures.
   \item We provide a theoretical perspective on why heterogeneous predictive dynamics can complement each other, when unifying them incurs a structural trade-off, and how their prediction errors propagate during joint rollout.
   \item We empirically demonstrate the effectiveness of function alignment across four physical prediction settings, ranging from controlled simulations to real-world storm nowcasting, with consistent improvements in long-horizon prediction across both perceptual and analytic domains.
\end{itemize}

\vfill
\section{Related Work}
\label{relatedwork}

A large body of work in multimodal machine learning studies how to align heterogeneous modalities through shared or coordinated representations. Earlier approaches often employ multi-stream architectures, where different modalities are processed by separate encoding branches and interact through cross-modal attention mechanisms, enabling fine-grained exchange of information between modalities like vision and natural language \citep{tan2019lxmert, tsai2019multimodal, lu2019vilbert, zheng2022multi, copet2023simple}. Another line of work adopts unified or single-branch modeling strategies, where signals from different modalities are mapped into a common form of representation through discretization or projection, and then modeled by a single backbone \citep{wang2023neural, lu2024unified, lei2025scalability, zhou2025unialign, zhou2025transfusion}. This paradigm has been largely motivated by the success of large-scale contrastive pretraining \citep{radford2021learning, jia2021scaling, wu2023large}, which learns modality-invariant embedding spaces that facilitate joint reasoning and generation across modalities \citep{kim2021vilt, liu2023visual, li2023blip, zhang2023adding}. Despite their effectiveness, these approaches primarily focus on aligning the representations across modalities \citep{eslami2025mitigate, abbasi2025clip, takishita2025llms}, while largely underutilizing the respective dynamics inherent to each modality.

Beyond representation alignment, sequential prediction systems have long combined models that capture complementary aspects of the same process. Classical speech recognition systems exemplify this pattern by integrating acoustic models with language models through probabilistic decoding \citep{hinton2012deep, hannun2014deep, povey2016purely}, while related designs appear in machine translation \citep{gulcehre2015using}. In state estimation, Kalman and particle filters use incoming observations to update state estimates \citep{kalman1960new,gordon1993novel}. In our primary setting, neither representation is observed beyond the initial prompt. Hybrid models can likewise forecast autonomously by augmenting physical dynamics with learned corrections \citep{psichogios1992hybrid,yin2021augmenting}. Their components typically predict a single trajectory, whereas our two predictors exchange corrections while generating separate trajectories.

The recently proposed function alignment framework \citep{xia2025function} offers a perspective that bridges representation-level alignment and modular system-wise composition by allowing multiple autoregressive models to interact during the prediction process. Several recent works explore related forms of cross-model interaction. For example, \citet{bansal2024llm} inject latent information from one pretrained model into another via cross-attention to share model-exclusive knowledge, while the cross-attentive variant of \citet{jiang2025versatile} aligns two pretrained models to unify the processing of conditioning and target signals in conditional generation. These approaches demonstrate the benefits of cross-model information flow, but rely on unidirectional adaptation. Mixture-of-Transformers \citep[MoT;][]{liang2025mixture} jointly trains modality-specific Transformers that interact through global self-attention. \citet{zayats2024zipper} investigate mutual interaction between pretrained components through cross-attention layers, yet decode one modality at a time. Our work studies post-hoc function alignment between heterogeneous autoregressive dynamics, enabling bidirectional adaptation across different modalities and supporting fully unconditional joint generation. What defines the alignment is how the two predictors influence each other's predictions across time steps, not the placement of the adapters within a network.

\section{Methodology}
\label{methodology}

\subsection{Function Alignment}
\label{sec:fa_definition}

We consider two temporally paired sequences $\boldsymbol{x}_{1:T}$ and $\boldsymbol{z}_{1:T}$ that describe the same underlying process. In our setting, $x_t$ is a \emph{perceptual observation} and $z_t$ an \emph{analytic state}. For example, $x_t$ may be a video frame and $z_t$ the positions and velocities of the objects in view. Suppose that each sequence can already be predicted from its own history (Figure~\ref{fig:teaser-standalone}):
\begin{equation}
    \hat x_t^0 = f_x(x_{<t}), \qquad \hat z_t^0 = f_z(z_{<t}).
    \label{eq:fa_native}
\end{equation}
We call $f_x$ and $f_z$ the \emph{native dynamics} of the two representations. For a probabilistic predictor, we include its decoding rule in the definition of the function.

\paragraph{Coupling the predictors.} The idea behind function alignment \citep{xia2025function} is simple: instead of replacing the two predictors with a single model, we adapt each to make use of the other's history. We implement this post-hoc alignment with two directional adapters, $\mathcal A_{z\to x}$ and $\mathcal A_{x\to z}$. Given a paired prompt of length $P$, the two adapted functions generate the subsequent trajectories for $t>P$:
\begin{equation}
    \begin{aligned}
        \hat x_t &= \mathcal A_{z\to x}[f_x](\hat x_{<t},\hat z_{<t}),\\
        \hat z_t &= \mathcal A_{x\to z}[f_z](\hat z_{<t},\hat x_{<t}).
    \end{aligned}
    \label{eq:fa_coupled}
\end{equation}
Here $(\hat x_t,\hat z_t)=(x_t,z_t)$ for $t\leq P$. Both predictors read the same joint history through step $t-1$. Only after both predictions have been made do we append them to their respective histories. Neither sequence receives further observations.

\paragraph{What is preserved?} A unified model with two output heads could also map the joint history to a pair of predictions (Figure~\ref{fig:teaser-flat}). What distinguishes the two constructions is the role of $f_x$ and $f_z$. In \eqref{eq:fa_coupled}, each remains responsible for advancing its own sequence. Removing the cross-stream adaptations leaves two predictors that can still run independently. There is no requirement that their internal computations correspond: one adapter may augment the context of a neural network while the other corrects the output of a numerical solver.

\paragraph{Bidirectional feedback.} The green arrows in Figure~\ref{fig:teaser-fa} show how the two predictions enter each other's histories. A prediction $\hat x_t$ can influence $\hat z_{t+1}$, which in turn can influence $\hat x_{t+2}$. Thus the predictor that supplies a correction can itself benefit from it two steps later. This feedback is absent when we condition on a fixed trajectory or combine two independently generated trajectories only after rollout.

\subsection{A Theoretical Perspective on Function Alignment}
\label{theory}
\label{sec:fa_theory}

We first distinguish the benefit of sharing information from the potential cost of sharing a predictive model. We then examine how errors propagate when the two predictors generate the histories they share.

\paragraph{What can one predictor correct in the other?}
\label{sec:theory_single}\label{thm:single_view_decomp}\label{prop:error_profile}
Without loss of generality, we consider the $x\!\rightarrow\!z$ direction, with the reverse direction following analogously. We write $m_z^\star$ for the optimal prediction of $z_t$ under squared loss, with the arguments indicating the available histories:
\[
    m_z^\star(z_{<t})=\mathbb E[z_t\mid z_{<t}], \qquad
    m_z^\star(x_{<t},z_{<t})=\mathbb E[z_t\mid x_{<t},z_{<t}].
\]
Let $\bar z_t^0$ be the mean of the native prediction $\hat z_t^0=f_z(z_{<t})$ over independent training samples at a fixed history. The mean squared prediction error decomposes into four terms, which we call the predictor's \emph{error profile}:
\begin{equation}
    \begin{aligned}
    \mathbb E\big[\|z_t-\hat z_t^0\|_2^2\big]
      &= \underbrace{\mathbb E\big[\|z_t-m_z^\star(x_{<t},z_{<t})\|_2^2\big]}_{\text{noise}}
       + \underbrace{\mathbb E\big[\|m_z^\star(x_{<t},z_{<t})-m_z^\star(z_{<t})\|_2^2\big]}_{\text{representational bias}} \\
      &\quad + \underbrace{\mathbb E\big[\|m_z^\star(z_{<t})-\bar z_t^0\|_2^2\big]}_{\text{prior model bias}}
       + \underbrace{\mathbb E\big[\|\bar z_t^0-\hat z_t^0\|_2^2\big]}_{\text{variance}}.
    \end{aligned}
    \label{eq:error_profile}
\end{equation}
The first term remains even with both histories. The second is the cost of observing only $z_{<t}$. The last two measure how far $f_z$ falls short of the optimum given $z_{<t}$. For a fixed physical rule, $\bar z_t^0=\hat z_t^0$ and the variance vanishes.

For a given $f_z$, the optimal additive correction is the part of its residual predictable from the two histories:
\begin{equation}
    \underbrace{\mathbb E[z_t-\hat z_t^0\mid x_{<t},z_{<t}]}_{\text{optimal correction}}
    =\underbrace{m_z^\star(x_{<t},z_{<t})-m_z^\star(z_{<t})}_{\text{change due to }x_{<t}}
    +\underbrace{m_z^\star(z_{<t})-\hat z_t^0}_{\text{native prediction gap}}.
    \label{eq:optimal_correction}
\end{equation}
In the video example, past frames may reveal the effects of a force omitted from the analytic state, giving rise to the first term. If the state fully determines its own future, only the second term remains. The perceptual predictor may still help correct an approximate numerical solver by providing a different estimate of the same dynamics (Appendix~\ref{app:fa_theory}).

\paragraph{Why keep the predictors separate?}
\label{sec:shared_dynamics_mismatch}
Sharing histories does not require sharing the features used to make both predictions. To see when this distinction matters, consider a unified model with two linear prediction heads and $D$ shared features. The two optimal predictions $m_x^\star(x_{<t},z_{<t})$ and $m_z^\star(x_{<t},z_{<t})$ are functions of the same joint history. Let $V_x$ and $V_z$ denote the spaces spanned by their respective coordinate functions, with dimensions $r_x$ and $r_z$. The minimum number of shared features needed to express both exactly is
\begin{equation}
    \dim(V_x+V_z)=r_x+r_z-\dim(V_x\cap V_z).
    \label{eq:joint_dimension}
\end{equation}
If the spaces have no common direction, $D$ features may suffice for either prediction alone but fall short of the $r_x+r_z$ needed for both.

Even if the unified model only needs to correct a physical rule $f_z$, it must still predict both $x_t$ and the residual $z_t-f_z(z_{<t})$. A smaller residual need not require fewer features. Likewise, even with sufficient capacity, a single regularization strength can be a poor choice for two targets with different noise levels. Appendix~\ref{app:shared_dynamics_mismatch} quantifies both trade-offs. Preserving $f_x$ and $f_z$ allows us to reuse the features and priors of each predictor and to fit the two corrections separately.

\paragraph{How does a correction return to the predictor that supplied it?}
\label{prop:coupled_rollout}
So far we have taken $x_{<t}$ and $z_{<t}$ as given. During autonomous rollout, the predictors instead use $\hat x_{<t}$ and $\hat z_{<t}$, which may already contain errors. Let $e_{x,t}$ and $e_{z,t}$ measure the discrepancies between the generated and true histories through step $t$, and let $\eta_{x,t+1}$ and $\eta_{z,t+1}$ denote the next-step errors of the adapted predictors given true histories. Under a local Lipschitz assumption on the two history updates (Appendix~\ref{app:rollout_details}),
\begin{equation}
    \begin{pmatrix}e_{x,t+1}\\e_{z,t+1}\end{pmatrix}
    \leq
    \begin{pmatrix}L_{xx}&L_{xz}\\L_{zx}&L_{zz}\end{pmatrix}
    \begin{pmatrix}e_{x,t}\\e_{z,t}\end{pmatrix}
    +\begin{pmatrix}\eta_{x,t+1}\\\eta_{z,t+1}\end{pmatrix}.
    \label{eq:coupled_recursion}
\end{equation}
The inequality holds componentwise. The diagonal entries correspond to the horizontal arrows in Figure~\ref{fig:teaser-fa}. The off-diagonal entries correspond to the green arrows and bound each update's sensitivity to errors in the other history. With only $z\!\rightarrow\!x$ active, errors in $z$ can propagate into $x$, but $x$ cannot affect the trajectory it receives. Restoring $x\!\rightarrow\!z$ allows $x$ to correct that trajectory. It also opens a path along which its own errors can return. Which effect dominates is an empirical question that we examine by disabling each direction in turn (Section~\ref{sec:diagnostics}).

\subsection{Aligning Perceptual and Analytic Dynamics}
\label{sec:pa_instantiation}

\begin{figure}[t]
    \centering
    \includegraphics[width=\linewidth]{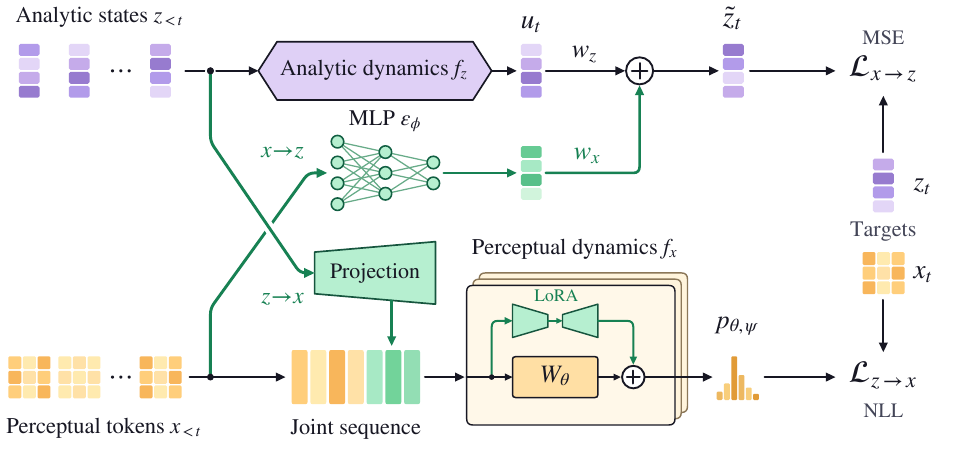}
    \caption{An instantiation of function alignment, shown for one prediction step during training. The adapters (green) condition the video model on past analytic states and use past perceptual tokens to correct the state prediction. The targets are the current state $z_t$ and the tokens of frame $x_t$.}
    \label{fig:fa_arch}\label{fig:fa}
\end{figure}

We instantiate \eqref{eq:fa_coupled} with learned perceptual dynamics $f_x$ and rule-based analytic dynamics $f_z$ (Figure~\ref{fig:fa_arch}).

\paragraph{Conditioning the perceptual dynamics ($z\!\rightarrow\!x$).}
For video, we represent each frame $x_t$ as a sequence of discrete \emph{perceptual tokens}. To predict the tokens of the next frame, we condition the pretrained video model on past analytic states $z_{<t}$ as well as past frames $x_{<t}$:
\begin{equation}
    p_\theta(x_t\mid x_{<t})
    \quad\longrightarrow\quad
    p_{\theta,\psi}(x_t\mid x_{<t},z_{<t}).
    \label{eq:perceptual_context}
\end{equation}
We project the analytic states into the embedding space of the perceptual tokens and concatenate the two token sequences. A causal mask lets each frame attend only to states from earlier time steps. We adapt the Transformer decoder \citep{vaswani2017attention,radford2018improving} through low-rank updates (LoRA; \citealp{hu2022lora}). Here $\theta$ denotes the frozen weights and $\psi$ the parameters learned during adaptation. Appendix~\ref{app:adapter_mechanism} compares alternative conditioning mechanisms.

\paragraph{Correcting the analytic dynamics ($x\!\rightarrow\!z$).}
Let $u_t=f_z(z_{<t})$ be the native state prediction. Following \eqref{eq:optimal_correction}, we seek to predict the part of the residual $z_t-u_t$ explained by the two histories. We leave $f_z$ unchanged and combine its prediction with the adapter output:
\begin{equation}
    \tilde z_t = w_z\,u_t + w_x\,\epsilon_\phi(x_{<t},z_{<t},u_t).
    \label{eq:x2z_general}
\end{equation}
Here $w_z$ and $w_x$ are scalar weights. In Figure~\ref{fig:fa_arch}, $\epsilon_\phi$ is a multilayer perceptron that reads recent perceptual tokens alone. More generally, it can also use the state history and the prediction to be corrected (Section~\ref{sec:stress_tests}). We append $\tilde z_t$ rather than $u_t$ to the history used by both predictors.

\subsection{Training and Inference}
\label{sec:fa_training}

\paragraph{Training the adapters separately.}
We train on paired trajectories $(\boldsymbol{x}_{1:T},\boldsymbol{z}_{1:T})$ using teacher forcing. Each adapter receives ground-truth histories, so neither depends on predictions from the other during training. Their trainable parameters are disjoint. For paired video frames and analytic states, we minimize
\begin{align}
    \mathcal L_{z\to x}(\psi) &= \mathbb E\big[-\log p_{\theta,\psi}(x_t\mid x_{<t},z_{<t})\big], \label{eq:z4x}\\
    \mathcal L_{x\to z}(\phi,w_z,w_x) &= \mathbb E\big[\|z_t-\tilde z_t\|_2^2\big], \label{eq:x4z}
\end{align}
where the expectations average over paired examples and prediction steps. The first loss sums the negative log probabilities of the perceptual tokens in a frame. On CLEVRER the state loss uses standardized errors on the six active coordinates of each object present. On SEVIR we use mean squared error for both normalized fields.

\paragraph{Rolling out the predictors together.}
After the paired prompt, we substitute the generated histories for the true histories in \eqref{eq:perceptual_context} and \eqref{eq:x2z_general}. At each step we generate the perceptual tokens for the next frame and compute the corrected analytic state, then append both to their respective histories. The adapters now affect each other's inputs even though they were trained separately.

\section{Experiments}
\label{experiments}

We first ask whether preserving separate dynamics improves joint prediction over a unified model. We then examine what each direction of alignment contributes and how a predictor can benefit from the corrections it supplies.

\subsection{Experimental Settings}
\label{sec:exp_settings}

We evaluate FA in four settings. We first study two controlled systems, a wind-affected bouncing ball (WBB) and a double pendulum (DP). In Section~\ref{sec:stress_tests}, we extend the comparison to multi-object collisions (CLEVRER) and real-world storm nowcasting (SEVIR).

\begin{figure}[t]
    \centering
    \includegraphics[width=\linewidth]{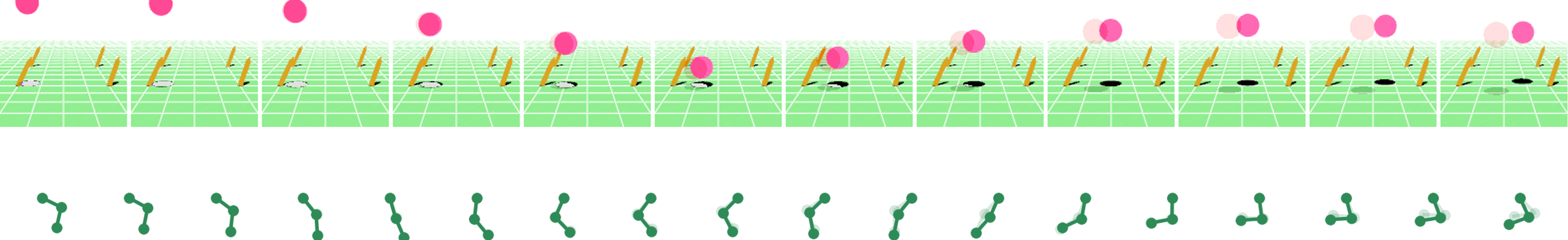}
    \caption{WBB (top) and DP (bottom), from left to right. Faint overlays show the predictions of the wind-free equations and the Euler integrator, respectively. In WBB, the tilt of the golden markers indicates wind direction and strength; here the markers lean to the right, and the ball drifts away from the wind-free prediction in the same direction. The predictors do not see these overlays.}
    \label{fig:envs}
\end{figure}

WBB and DP both pair a video with a sequence of analytic states (Figure~\ref{fig:envs}). They differ in what the video can contribute to state prediction, illustrating the two terms in \eqref{eq:optimal_correction}.

\paragraph{Wind-Affected Bouncing Ball (WBB).}
The state records the position and velocity of a ball moving in three dimensions. The analytic dynamics account for gravity and collisions with the ground but omit the time-varying wind acting on the ball. The motion of the background texture in the video reveals the direction and strength of the wind. The video can therefore help predict where the ball will move even when its position and velocity are known. We train on 20-frame sequences and use the first three frames and their states as the prompt.

\paragraph{Double Pendulum (DP).}
The two joint angles and angular velocities fully specify the state. We advance the state by Euler integration, whereas the reference trajectories use an adaptive Runge--Kutta solver. Even small integration errors can grow rapidly. Can the video help correct them when it reveals no missing physical variable? We train on 30-frame sequences and use only the first frame and its state as the prompt.

In both systems, a ResNet-based VQ-VAE \citep{he2016deep,van2017neural} encodes frames as discrete tokens. We pretrain a Transformer with rotary temporal embeddings \citep{su2024roformer} to predict these tokens, then adapt it as in Section~\ref{sec:pa_instantiation}. Appendices~\ref{app:dataset}--\ref{app:training} give the simulation and training details.

\subsection{Baselines and Evaluation}
\label{sec:baselines}

\paragraph{Unified dynamics.}
We compare full function alignment (Full FA) with two unified models following the shared-backbone approach to multimodal prediction \citep{lu2024unified,chen2025drivinggpt}. All three models start from the same pretrained video backbone and have access to both histories. They differ in how they advance the analytic state.

\emph{Uni-Abs} adds a head to the video backbone to predict $z_t$ directly. \emph{Uni-Res} instead predicts a residual to add to the native state prediction $f_z(z_{<t})$ \citep{um2020solver,koehler2024apebench}. Uni-Res and FA thus use the same equations of motion. In Uni-Res, the network predicting the video also computes the state correction. In FA, a separate adapter computes it.

\paragraph{Evaluation.}
Our primary evaluation is \emph{unconditional co-generation}. After the paired prompt, each model generates both trajectories without further observations. We report pixel mean absolute error (MAE) for video and $\ell_2$ error in ball position (WBB) or joint angles (DP) for the analytic state. For each trajectory, we report the mean error over all predicted steps and the error at the final step.

FA also supports \emph{conditional generation} in either direction without retraining (Appendix~\ref{app:conditional}).

\subsection{Unconditional Co-Generation}
\label{sec:quant_results}\label{sec:main_controlled}

\begin{table}[t]
    \centering
    \caption{Unconditional co-generation at the training sequence length. Mean averages errors over all predicted steps; Final reports the last step. Each entry gives the mean $\pm$ sample standard deviation across three adaptation seeds. Bold marks the lowest error per system and column.}
    \label{tab:uncd_corrected}
    \medskip
    \small
    \setlength{\tabcolsep}{3pt}
    \begin{tabular*}{\linewidth}{@{\extracolsep{\fill}}llrrrr@{}}
        \toprule
        \multirow{2}{*}[-2.41pt]{System} & \multirow{2}{*}[-2.41pt]{Model} & \multicolumn{2}{c}{State error ($z$)\,$\downarrow$} & \multicolumn{2}{c}{Pixel MAE ($x$) $\times 10^3$\,$\downarrow$} \\
        \cmidrule(lr){3-4}\cmidrule(lr){5-6}
        & & Mean & Final & Mean & Final \\
        \midrule
        \textbf{WBB} & Uni-Abs & $0.1871\,{\scriptstyle\pm 0.0096}$ & $0.3319\,{\scriptstyle\pm 0.0109}$ & $18.88\,{\scriptstyle\pm 0.24}$ & $25.62\,{\scriptstyle\pm 0.24}$ \\
         & Uni-Res & $0.1033\,{\scriptstyle\pm 0.0010}$ & $0.2661\,{\scriptstyle\pm 0.0060}$ & $17.70\,{\scriptstyle\pm 0.01}$ & $23.99\,{\scriptstyle\pm 0.07}$ \\
         & \textbf{Full FA} & $\mathbf{0.0512}\,{\scriptstyle\pm 0.0013}$ & $\mathbf{0.1495}\,{\scriptstyle\pm 0.0019}$ & $\mathbf{17.50}\,{\scriptstyle\pm 0.10}$ & $\mathbf{22.50}\,{\scriptstyle\pm 0.21}$ \\
        \midrule
        \textbf{DP} & Uni-Abs & $0.655\,{\scriptstyle\pm 0.010}$ & $1.988\,{\scriptstyle\pm 0.017}$ & $27.21\,{\scriptstyle\pm 0.07}$ & $44.07\,{\scriptstyle\pm 0.25}$ \\
         & Uni-Res & $0.896\,{\scriptstyle\pm 0.017}$ & $3.938\,{\scriptstyle\pm 0.124}$ & $32.63\,{\scriptstyle\pm 0.26}$ & $49.60\,{\scriptstyle\pm 0.10}$ \\
         & \textbf{Full FA} & $\mathbf{0.353}\,{\scriptstyle\pm 0.031}$ & $\mathbf{1.328}\,{\scriptstyle\pm 0.080}$ & $\mathbf{25.97}\,{\scriptstyle\pm 0.20}$ & $\mathbf{42.89}\,{\scriptstyle\pm 0.84}$ \\
        \bottomrule
    \end{tabular*}
\end{table}

\begin{figure}[t]
    \centering
    \includegraphics[width=\linewidth]{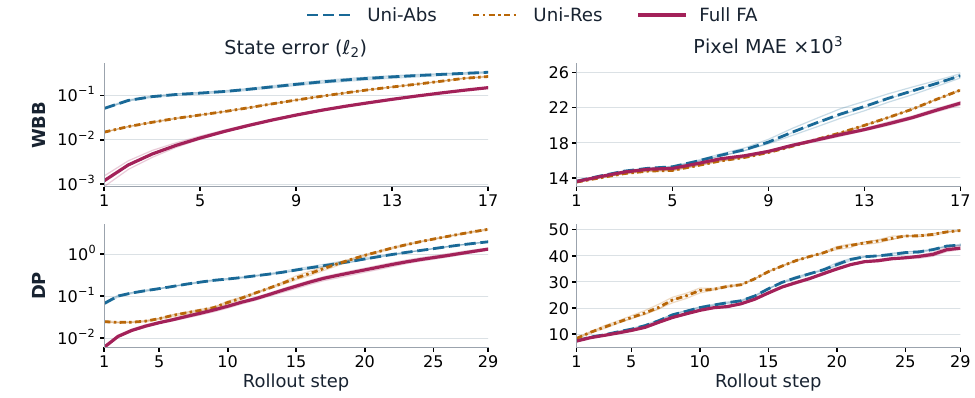}
    \caption{Prediction error at each rollout step during unconditional co-generation. Lower is better in all four panels. Thin lines show individual seeds and thick lines their means.}
    \label{fig:uncd_corrected}
\end{figure}

At the training sequence length, Full FA has the lowest mean and final-step errors in both domains on both systems (Table~\ref{tab:uncd_corrected}). The gains emerge at different times (Figure~\ref{fig:uncd_corrected}). On WBB, FA predicts the ball position more accurately from the first step, yet its video predictions initially trail those of Uni-Res. By the final step, FA has $6.2\%$ lower pixel MAE than Uni-Res. On DP, FA leads in both domains throughout.

Access to the equations of motion alone does not explain the gains. On WBB, Uni-Res improves on Uni-Abs, yet FA uses the same equations as Uni-Res and cuts mean position error by a further $50.5\%$. On DP, FA reduces mean angle error by $46.1\%$ relative to Uni-Abs, the better unified model.

Taken together, these results show that FA predicts both trajectories more accurately than either unified baseline on WBB and DP. We next test whether these gains persist when we extend the prediction horizon or increase the capacity of the adapters.

\begin{table}[t]
    \centering
    \caption{Length extrapolation. We average errors only over frames beyond the training length and report the mean $\pm$ sample standard deviation across three adaptation seeds. Pixel MAE is scaled by $10^3$.}
    \label{tab:long_summary}
    \medskip
    \small
    \setlength{\tabcolsep}{3pt}
    \begin{tabular*}{\linewidth}{@{\extracolsep{\fill}}lrrrr@{}}
        \toprule
        \multirow{2}{*}[-2.41pt]{Model} & \multicolumn{2}{c}{WBB} & \multicolumn{2}{c}{DP} \\
        \cmidrule(lr){2-3}\cmidrule(lr){4-5}
        & Position error\,$\downarrow$ & Pixel MAE\,$\downarrow$ & Angle error\,$\downarrow$ & Pixel MAE\,$\downarrow$ \\
        \midrule
        Uni-Abs & $0.8239\,{\scriptstyle\pm0.0107}$ & $37.90\,{\scriptstyle\pm0.59}$ & $5.0113\,{\scriptstyle\pm0.0430}$ & $66.48\,{\scriptstyle\pm0.14}$ \\
        Uni-Res & $2.3426\,{\scriptstyle\pm0.0829}$ & $38.67\,{\scriptstyle\pm0.47}$ & $9.6705\,{\scriptstyle\pm0.1141}$ & $66.43\,{\scriptstyle\pm0.12}$ \\
        \textbf{Full FA} & $\mathbf{0.5013}\,{\scriptstyle\pm0.0051}$ & $\mathbf{35.59}\,{\scriptstyle\pm0.22}$ & $\mathbf{4.7483}\,{\scriptstyle\pm0.1391}$ & $\mathbf{65.97}\,{\scriptstyle\pm0.22}$ \\
        \bottomrule
    \end{tabular*}
\end{table}

\begin{figure}[t]
    \centering
    \includegraphics[width=0.82\linewidth]{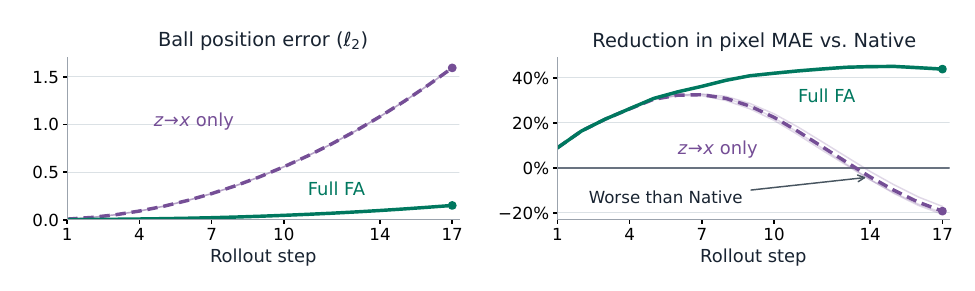}
    \caption{Feedback on WBB. Left: ball position error. Right: reduction in pixel MAE relative to using no states, computed from three-seed means (thin lines: individual seeds). The video predictions initially coincide because both use the same prompt.}
    \label{fig:feedback}
\end{figure}

\begin{table}[!t]
    \centering
    \caption{Adapter capacity. We report horizon means at two higher LoRA ranks per model (one seed, full WBB test set and a common DP subset). Pixel MAE is scaled by $10^3$.}
    \label{tab:rank_summary}
    \medskip
    \small
    \setlength{\tabcolsep}{3pt}
    \begin{tabular*}{\linewidth}{@{\extracolsep{\fill}}llcrrrr@{}}
        \toprule
        \multirow{2}{*}[-2.41pt]{Level} & \multirow{2}{*}[-2.41pt]{Model} & \multirow{2}{*}[-2.41pt]{Rank} & \multicolumn{2}{c}{WBB} & \multicolumn{2}{c}{DP} \\
        \cmidrule(lr){4-5}\cmidrule(lr){6-7}
        & & & Position error\,$\downarrow$ & Pixel MAE\,$\downarrow$ & Angle error\,$\downarrow$ & Pixel MAE\,$\downarrow$ \\
        \midrule
        \multirow{3}{*}{L1} & Uni-Abs & 48 & $0.1635$ & $18.43$ & $0.6412$ & $\mathbf{31.52}$ \\
         & Uni-Res & 48 & $0.09754$ & $17.55$ & $1.243$ & $37.55$ \\
         & \textbf{Full FA} & 40 & $\mathbf{0.05183}$ & $\mathbf{16.94}$ & $\mathbf{0.4912}$ & $32.51$ \\
        \midrule
        \multirow{3}{*}{L2} & Uni-Abs & 96 & $0.1513$ & $18.13$ & $0.6969$ & $31.31$ \\
         & Uni-Res & 96 & $0.09815$ & $17.57$ & $1.089$ & $37.92$ \\
         & \textbf{Full FA} & 88 & $\mathbf{0.05191}$ & $\mathbf{17.05}$ & $\mathbf{0.4154}$ & $\mathbf{28.77}$ \\
        \bottomrule
    \end{tabular*}
\end{table}

\paragraph{Length extrapolation.}
We evaluate the same checkpoints on new sequences twice as long as those seen in training, without extending the prompt. We measure extrapolation by averaging errors over the second half of each sequence, beyond the training horizon (Table~\ref{tab:long_summary}; Appendix~\ref{app:extrapolation}). On WBB, FA reduces position error by $39.2\%$ and pixel MAE by $6.1\%$ relative to Uni-Abs, the better unified model on both metrics. On DP, FA retains a $5.2\%$ advantage over Uni-Abs in angle error, but all three models are within $1\%$ of one another in pixel MAE.

\paragraph{Adapter capacity.}
We repeat the standard-length comparison at two higher LoRA ranks per model. For FA, we retrain the $z\!\rightarrow\!x$ adapter and keep the $x\!\rightarrow\!z$ adapter fixed. For the unified models, the additional capacity is shared across both predictions. FA has the lowest mean state error in all four comparisons and the lowest mean pixel MAE in three (Table~\ref{tab:rank_summary}; Appendix~\ref{app:capacity_diagnostic}). At the highest ranks, its mean state error remains $47.1\%$ below Uni-Res on WBB and $40.4\%$ below Uni-Abs on DP.

So far, we have compared FA as a whole with unified models. We next examine two design choices within FA: whether to align the predictors in both directions and how to incorporate the state history into the video model.

\subsection{Ablation Studies}
\label{sec:ablations}\label{sec:diagnostics}

\suppressfloats[t]
\begin{table}[t]
    \centering
    \caption{Directional ablations during unconditional co-generation. Filled circles mark active adapters. Entries are horizon means $\pm$ sample standard deviations across three seeds (pixel MAE $\times 10^3$).}
    \label{tab:direction_ablation}
    \medskip
    \small
    \setlength{\tabcolsep}{3pt}
    \begin{tabular*}{\linewidth}{@{\extracolsep{\fill}}ccrrrr@{}}
        \toprule
        \multicolumn{2}{c}{Active directions} & \multicolumn{2}{c}{WBB} & \multicolumn{2}{c}{DP} \\
        \cmidrule(lr){1-2}\cmidrule(lr){3-4}\cmidrule(lr){5-6}
        $x\!\rightarrow\!z$ & $z\!\rightarrow\!x$ & Position error\,$\downarrow$ & Pixel MAE\,$\downarrow$ & Angle error\,$\downarrow$ & Pixel MAE\,$\downarrow$ \\
        \midrule
        -- & -- & $0.5810\,{\scriptstyle\pm 0.0000}$ & $28.42\,{\scriptstyle\pm 0.01}$ & $1.272\,{\scriptstyle\pm 0.000}$ & $27.16\,{\scriptstyle\pm 0.10}$ \\
        $\bullet$ & -- & $0.0523\,{\scriptstyle\pm 0.0012}$ & $28.42\,{\scriptstyle\pm 0.01}$ & $0.378\,{\scriptstyle\pm 0.021}$ & $27.16\,{\scriptstyle\pm 0.10}$ \\
        -- & $\bullet$ & $0.5810\,{\scriptstyle\pm 0.0000}$ & $25.51\,{\scriptstyle\pm 0.34}$ & $1.272\,{\scriptstyle\pm 0.000}$ & $26.61\,{\scriptstyle\pm 0.12}$ \\
        $\bullet$ & $\bullet$ & $\mathbf{0.0512}\,{\scriptstyle\pm 0.0013}$ & $\mathbf{17.50}\,{\scriptstyle\pm 0.10}$ & $\mathbf{0.353}\,{\scriptstyle\pm 0.031}$ & $\mathbf{25.97}\,{\scriptstyle\pm 0.20}$ \\
        \bottomrule
    \end{tabular*}
\end{table}

\paragraph{Direction of alignment.}
We disable one or both adapters at inference without retraining, retaining the adapted spatial embeddings (Table~\ref{tab:direction_ablation}). With both adapters off (\emph{Native}), the two predictors evolve independently. Enabling $x\!\rightarrow\!z$ alone reduces mean state error by $91.0\%$ on WBB and $70.3\%$ on DP. Enabling $z\!\rightarrow\!x$ alone also reduces mean video error in both systems, even though the states come from the uncorrected analytic dynamics.

Does either predictor gain anything from sending information back? For the video predictor, we keep $z\!\rightarrow\!x$ active and restore $x\!\rightarrow\!z$. This leaves the video predictor's own update rule unchanged. Any improvement in its forecasts must therefore come through the state trajectory it helps generate.

Figure~\ref{fig:feedback} illustrates this effect on WBB. The wind-free trajectory helps the video predictor for the first 13 steps but misleads it thereafter in all three seeds. At the final step, using the uncorrected states increases pixel MAE by $19.2\%$ relative to using no states. Allowing the video predictor to correct those states turns this penalty into a $43.9\%$ reduction (Appendix~\ref{app:exp}, Table~\ref{tab:joint_details}).

Averaged over the rollout, restoring $x\!\rightarrow\!z$ reduces video error by $31.4\%$ on WBB and $2.4\%$ on DP relative to $z\!\rightarrow\!x$ alone. Conversely, restoring $z\!\rightarrow\!x$ reduces state error by $2.1\%$ and $6.7\%$ relative to $x\!\rightarrow\!z$ alone. In both systems, each predictor thus benefits from closing the feedback loop, although the gains are asymmetric.

Appendix~\ref{app:conditional} examines how these gains relate to each predictor's sensitivity to noise in the other history or to replacing it with a history from another sequence.

\begin{table}[!t]
    \centering
    \caption{Adapter designs for $z\!\rightarrow\!x$ on WBB. We report pixel MAE ($\times 10^3$) during unconditional co-generation on the same test subset (Appendix~\ref{app:adapter_mechanism}).}
    \label{tab:adapter_design}
    \medskip
    \small
    \begin{tabular*}{0.76\linewidth}{@{\extracolsep{\fill}}lrr@{}}
        \toprule
        Adapter design & Mean\,$\downarrow$ & Final\,$\downarrow$ \\
        \midrule
        Fusion at the output logits & $27.9$ & $39.2$ \\
        Fusion at the input embeddings & $22.8$ & $30.4$ \\
        Cross-attention to state tokens & $20.4$ & $24.3$ \\
        Causal self-attention over the joint sequence & $\mathbf{17.5}$ & $\mathbf{23.0}$ \\
        \bottomrule
    \end{tabular*}
\end{table}

\paragraph{Adapter design.}
We compare four ways of introducing the analytic states into the video model on WBB (Table~\ref{tab:adapter_design}). Two designs fuse the representations at a single point, either at the input embeddings or at the output logits. The other two let the video model attend to the state history, either through a separate cross-attention layer or through causal self-attention over the joint token sequence in Figure~\ref{fig:fa_arch}.

Both attention-based adapters outperform input and output fusion. Among the four designs, causal self-attention achieves the lowest prediction error, reducing mean pixel MAE by $14.3\%$ relative to cross-attention. The same ordering holds when all four models receive identical ground-truth states (Appendix~\ref{app:adapter_mechanism}). The advantage of self-attention over cross-attention observed in prior work \citep{esser2024scaling,laurencon2024what} also holds in our Transformer-based FA system.

\subsection{Stress Tests: Multi-Object Collisions and Storm Nowcasting}
\label{sec:stress_tests}

In our two controlled systems, FA outperforms the unified models in predicting both the video and the underlying state. We now test whether this advantage extends to scenes with multiple interacting objects (CLEVRER) and to real-world storm nowcasting from satellite and radar observations (SEVIR).

\begin{table}[!t]
    \centering
    \caption{Unconditional co-generation on CLEVRER and SEVIR. The rows follow Figure~\ref{fig:teaser}: (a) standalone dynamics, (b) unified dynamics and (c) function alignment. Mean and Final denote horizon-mean and final-step MSE. For (b) and (c), we report means $\pm$ sample standard deviations over three adaptation seeds (four for CLEVRER RGB).}
    \label{tab:stress_tests}
    \medskip
    \small
    \setlength{\tabcolsep}{2pt}
    \begin{tabular*}{\linewidth}{@{\extracolsep{\fill}}llrrrr@{}}
        \toprule
        \multirow{2}{*}[-2.41pt]{System} & \multirow{2}{*}[-2.41pt]{Model} & \multicolumn{2}{c}{Analytic MSE ($z$)\,$\downarrow$} & \multicolumn{2}{c}{Perceptual MSE ($x$) $\times 10^3$\,$\downarrow$} \\
        \cmidrule(lr){3-4}\cmidrule(lr){5-6}
        & & Mean & Final & Mean & Final \\
        \midrule
        \multirow{4}{*}{\textbf{CLEVRER}} & (a) Native & $0.14703$ & $0.29112$ & $1.273$ & $1.840$ \\
         & (b) Uni-Abs & $0.08114\,{\scriptstyle\pm 0.00228}$ & $0.18167\,{\scriptstyle\pm 0.00814}$ & $1.161\,{\scriptstyle\pm 0.010}$ & $1.670\,{\scriptstyle\pm 0.018}$ \\
         & (b) Uni-Res & $0.07612\,{\scriptstyle\pm 0.00214}$ & $0.14659\,{\scriptstyle\pm 0.00238}$ & $1.153\,{\scriptstyle\pm 0.012}$ & $1.668\,{\scriptstyle\pm 0.023}$ \\
         & (c) \textbf{Full FA} & $\mathbf{0.07582}\,{\scriptstyle\pm 0.00061}$ & $\mathbf{0.14592}\,{\scriptstyle\pm 0.00077}$ & $\mathbf{1.146}\,{\scriptstyle\pm 0.007}$ & $\mathbf{1.650}\,{\scriptstyle\pm 0.013}$ \\
        \midrule
        \multirow{4}{*}{\textbf{SEVIR}} & (a) Native & $625.9$ & $1134.4$ & $84.59$ & $224.15$ \\
         & (b) Uni-Abs & $475.6\,{\scriptstyle\pm 8.4}$ & $924.7\,{\scriptstyle\pm 32.5}$ & $62.66\,{\scriptstyle\pm 1.50}$ & $158.42\,{\scriptstyle\pm 6.24}$ \\
         & (b) Uni-Res & $504.7\,{\scriptstyle\pm 19.1}$ & $991.9\,{\scriptstyle\pm 57.2}$ & $62.91\,{\scriptstyle\pm 1.53}$ & $157.60\,{\scriptstyle\pm 4.27}$ \\
         & (c) \textbf{Full FA} & $\mathbf{414.6}\,{\scriptstyle\pm 6.6}$ & $\mathbf{778.4}\,{\scriptstyle\pm 22.9}$ & $\mathbf{59.43}\,{\scriptstyle\pm 0.43}$ & $\mathbf{147.06}\,{\scriptstyle\pm 1.25}$ \\
        \bottomrule
    \end{tabular*}
\end{table}

\paragraph{CLEVRER.}
Following CLEVRER \citep{yi2020clevrer}, we simulate videos of objects moving and colliding. Each frame ($x_t$) is paired with the positions, orientations and velocities of all objects ($z_t$). Given three such pairs, the models predict the next 13 frames and the corresponding object states.

The native analytic dynamics extrapolate each object's motion at constant velocity. To correct individual trajectories after collisions, we replace the MLP in Figure~\ref{fig:fa_arch} with an attention module that uses each object's state to query recent perceptual tokens (Appendix~\ref{app:clevrer_snapshot}).

\paragraph{SEVIR.}
The SEVIR dataset \citep{veillette2020sevir} pairs satellite and radar observations of real storms. We use satellite infrared images of clouds ($x_t$) and radar maps of vertically integrated liquid (VIL, $z_t$), a measure of the liquid water in each atmospheric column. Unlike the simulated states, both fields are measured by sensors. Given six paired observations, the models forecast both fields at five-minute intervals for one hour.

A convolutional gated recurrent network (ConvGRU) predicts the infrared images, while an optical-flow model advects the latest radar field. The radar history modulates the ConvGRU's hidden states, and a convolutional adapter corrects the radar forecast. Both unified baselines use the same ConvGRU to predict both fields (Appendix~\ref{app:sevir}).

\begin{figure}[!t]
    \centering
    \includegraphics[width=0.90\linewidth]{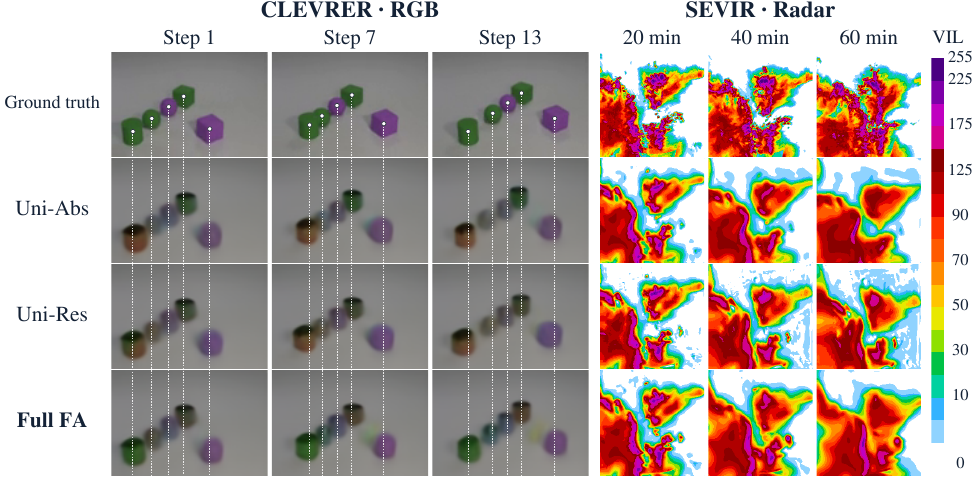}
    \caption{Example rollouts (seed 0). On CLEVRER (test), dashed lines mark ground-truth object centers. At step 13, both baselines place the rightmost cube too far left. On SEVIR (validation), FA better captures the high-VIL band connecting the two storm cells at 60 minutes.}
    \label{fig:stress_rollouts}
\end{figure}

\paragraph{Unconditional co-generation.}
Table~\ref{tab:stress_tests} compares standalone, unified and aligned dynamics (Figure~\ref{fig:teaser}). On both datasets, Full FA achieves the lowest mean and final-step MSE in both domains. Figures~\ref{fig:stress_rollouts} and~\ref{fig:additional_stress} show example rollouts.

On CLEVRER, Full FA reduces object-state MSE relative to Uni-Abs by $6.6\%$ on average and $19.7\%$ at the final step. Incorporating the constant-velocity prediction closes most of this gap: FA's final state error is only $0.45\%$ lower than that of Uni-Res. Its final RGB MSE is $1.20\%$ below Uni-Abs and $1.05\%$ below Uni-Res. These comparisons are descriptive because we also used the test split during exploration (Appendix~\ref{app:clevrer_snapshot}).

On SEVIR, Full FA outperforms both unified models throughout the forecast (Appendix~\ref{app:sevir}, Figure~\ref{fig:sevir_closed_loop}). With $1.27$M trainable parameters per model, Full FA reduces mean radar MSE by $12.8\%$ relative to Uni-Abs and $17.8\%$ relative to Uni-Res. The corresponding reductions in mean infrared MSE are $5.15\%$ and $5.52\%$. At one hour, the advantage over Uni-Res reaches $21.5\%$ for radar and $6.69\%$ for infrared, up from $11.2\%$ and $0.65\%$ at five minutes. For both fields, the pointwise $95\%$ paired bootstrap intervals over test events favor FA over each baseline at all 12 lead times in all three seeds.

\paragraph{Feedback on SEVIR.}
With the satellite predictor fixed, adding radar context to the correction adapter reduces radar MSE by $17.7\%$--$19.6\%$ and infrared MSE by $0.5\%$--$0.8\%$. On 60 validation events, enabling radar correction reduces infrared MSE by $0.65\%$--$0.78\%$ relative to one-way prediction (Appendix~\ref{app:sevir}).

\section{Limitations and Future Work}
\label{limitations}

We assume that each perceptual observation is paired with an analytic state at the same time step. For unpaired sequences, learning how to exchange corrections would also require establishing a temporal correspondence between the two histories.

We also restrict our attention to perception and prediction. The two predictors influence each other but do not act on the underlying process. In decision-making, actions informed by their predictions could in turn change the process being predicted.

During training, each adapter receives the true history of the other sequence. During rollout, it relies on the other predictor to generate that history. Two predictors may make systematically different errors, yet the adapter would see identical training data in either case. We are therefore investigating how to adapt to a particular predictor by training on the trajectories it generates. A further question is whether a representation of the predictive function itself can help anticipate errors that do not appear in those trajectories.

\section{Conclusion}
We studied how to jointly predict the evolution of heterogeneous representations of the same process while preserving their distinct predictive dynamics. We instantiated function alignment between a learned perceptual predictor and a rule-based analytic predictor, allowing each to correct the other throughout a rollout.

Across four physical prediction tasks, function alignment outperformed the unified baselines in both domains. Our ablations further showed that a predictor can benefit from the very corrections it supplies to another. During joint rollout, it draws on a trajectory that it has itself helped correct.

More broadly, our results suggest that the complementarity of two representations lies not only in the information they carry, but also in the predictive functions they support.

\appendix
\section{Dataset Details}
\label{app:dataset}

The two simulated datasets, WBB and DP, consist of image sequences rendered at a spatial resolution of $128 \times 128$.
For each environment, we generate large-scale simulated trajectories and split them into disjoint subsets for representation learning, alignment training, and evaluation.

Specifically, for each dataset we generate $100{,}000$ sequences for pretraining the perceptual models (VQ-VAE and RoFormer), and an additional $100{,}000$ sequences for training the function alignment modules.
For the main comparisons, we evaluate the first 512 DP test trajectories and all 1{,}046 WBB test groups (6{,}276 sequences). On DP we supply one frame--state pair and predict the next 29 steps. On WBB we supply three pairs and predict the next 17 steps.
All splits are non-overlapping and sampled independently. CLEVRER and SEVIR are described in Appendices~\ref{app:clevrer_snapshot} and~\ref{app:sevir}.

\subsection{Wind-Affected Bouncing Ball (WBB)}
\label{app:wbb}

The analytic dynamics for the Wind-Affected Bouncing Ball (WBB) environment are implemented using explicit Euler integration.
The analytic state at each time step consists of the ball position $\mathbf{p}_t \in \mathbb{R}^3$ and velocity $\mathbf{v}_t \in \mathbb{R}^3$.

The simulation uses a fixed time step of $\Delta t = 0.12$ seconds.
The ball has radius $r = 0.5$ and moves under gravity with acceleration $\mathbf{g} = (0, 0, -9.81)$.
Ground contact occurs at $z = 0$, and collisions with the ground are modeled using a restitution coefficient of $0.85$.

Wind is modeled as a stochastic external force evolving according to a Brownian motion in the horizontal plane.
At each time step, the wind vector $\mathbf{w}_t \in \mathbb{R}^3$ is updated as
\[
\mathbf{w}_{t+1}^{(x,y)} = \mathbf{w}_t^{(x,y)} + \boldsymbol{\epsilon}_t \sqrt{\Delta t},
\qquad
\boldsymbol{\epsilon}_t \sim \mathcal{N}(0, \sigma^2 I),
\]
where $\sigma = 0.05$, and the vertical component of wind is fixed to zero.
Wind effects are rendered visually but are not included in the analytic state.

The ball acceleration is computed as
\[
\mathbf{a}_t = \frac{\mathbf{f}_{\text{gravity}} + \mathbf{f}_{\text{wind}}}{m},
\]
where $\mathbf{f}_{\text{gravity}} = m \mathbf{g}$ and $\mathbf{f}_{\text{wind}} = \mathbf{w}_t$.
Velocity and position are then updated using Euler integration:
\[
\mathbf{v}_{t+1} = \mathbf{v}_t + \mathbf{a}_t \Delta t,
\qquad
\mathbf{p}_{t+1} = \mathbf{p}_t + \mathbf{v}_{t+1} \Delta t.
\]

\subsection{Double Pendulum (DP)}
\label{app:dp}
The analytic dynamics for the Double Pendulum (DP) environment are defined by the standard equations of motion for a planar double pendulum system.
The analytic state at each time step is a four-dimensional vector consisting of the angles and angular velocities of the two pendulums.

Physical parameters are fixed across all trajectories.
Both pendulums have unit length ($L_1 = L_2 = 1.0$) and unit mass ($M_1 = M_2 = 1.0$), and gravity is set to $g = 9.81$.
Trajectories are simulated over a time horizon of $t_{\text{stop}} = 3$ seconds.

Ground-truth trajectories are generated using a high-accuracy numerical solver based on adaptive Runge--Kutta integration (RK45).
Specifically, the system of ordinary differential equations is solved using \texttt{solve\_ivp} with dense evaluation at fixed time steps.

The analytic dynamics used for prediction are implemented using explicit Euler integration.
Formally, let $\mathbf{z}_t$ denote the analytic state consisting of the two pendulum angles and their angular velocities.
Given the continuous-time dynamics $\dot{\mathbf{z}} = f(\mathbf{z}, t)$, explicit Euler integration updates the state as
\begin{equation}
\mathbf{z}_{t+1} = \mathbf{z}_t + f(\mathbf{z}_t, t)\,\Delta t .
\end{equation}
Given an initial state, the system is evolved forward using a fixed step size of $\Delta t = 0.1$.
To reduce numerical instability, Euler integration is performed with $s$ substeps per time step. The integration step is divided into smaller increments of size $\Delta t / s$, where $s$ denotes the number of substeps, and the resulting trajectory is downsampled to the original temporal resolution. We set $s$ to 5 in our experiments.

Due to the chaotic nature of the double pendulum, small numerical errors introduced by Euler integration accumulate rapidly over time, leading to divergence from the ground-truth RK45 trajectories under long-horizon rollout.

\section{Model Architectures}
\label{app:model}

\subsection{Perceptual Model: VQ-VAE and RoFormer}
For WBB and DP, perceptual observations are modeled using a two-stage architecture consisting of a VQ-VAE for discrete representation learning followed by an autoregressive transformer for temporal modeling.

\paragraph{VQ-VAE.}
Video frames are encoded using a ResNet-18 backbone as the encoder of the VQ-VAE.
The encoder maps each frame to a grid of discrete latent codes drawn from a learned codebook.
For the DP environment, the VQ-VAE uses a codebook size of 256 with latent dimensionality $d_{\text{code}} = 32$ and embedding dimension $d_{\text{emb}} = 512$.
The decoder mirrors the encoder structure with $6$ layers and $2$ residual blocks per layer, each with $512$ hidden channels.
Unless otherwise specified, the same VQ-VAE architecture is used for WBB.

\paragraph{Perceptual Dynamics.}
The perceptual dynamics $f_x$ are modeled using a GPT-style transformer decoder with causal self-attention and rotary temporal positional embeddings.
For the WBB environment, the transformer uses a hidden dimension of $d_{\text{model}} = 768$, $12$ layers, and $8$ attention heads, with dropout set to $0.1$ and a maximum sequence length of $512$ tokens.
For DP, the Transformer also has $12$ layers, with a hidden dimension of $512$.
In both cases, the transformer operates on the discrete token sequences produced by the VQ-VAE and predicts future tokens autoregressively.

\subsection{Alignment Modules}

Perceptual-to-analytic alignment ($x \!\rightarrow\! z$) is implemented using a lightweight multi-layer perceptron.
Specifically, an MLP whose width is halved at every layer takes perceptual tokens from the recent history as input and outputs a corrective signal in the analytic state space.

Analytic-to-perceptual alignment ($z \!\rightarrow\! x$) is implemented by projecting analytic states into token embeddings and concatenating them with temporal-spatial image tokens.
The perceptual transformer is adapted to attend to these additional tokens causally using low-rank adaptation (LoRA).

\paragraph{LoRA Configuration.}
For full function alignment and variants, LoRA adapters use rank $r=16$ with scaling factor $\alpha=64$.
The unified baselines use a higher LoRA rank ($r=24$, $\alpha=96$) and have no separate $x\!\rightarrow\!z$ adapter. Table~\ref{tab:training_budget} reports the parameter allocation by stage. Appendix~\ref{app:capacity_diagnostic} compares the models at two higher ranks per system.
We freeze the pretrained Transformer blocks and update the spatial embeddings along with the adapters.

\section{Training Details}
\label{app:training}
We train all WBB and DP adapters with AdamW ($\beta_1=0.9$, $\beta_2=0.999$, $\epsilon=10^{-8}$), \texttt{bf16} mixed precision and cosine annealing without warm-up. Learning rates and training budgets vary by method and system. Table~\ref{tab:training_budget} gives the parameter counts. For Full FA, we continue training the $z\!\rightarrow\!x$ adapter for 2{,}000 steps with attention to the segment token masked and use the final checkpoint. For the unified baselines, we use checkpoints retained according to validation loss, except for Uni-Res on WBB (seed 2), for which we use the final checkpoint.

\begin{table}[t]
    \centering
    \normalsize
    \caption{Adaptation parameters of the main DP and WBB checkpoints. The $x\!\rightarrow\!z$ stage consists of the MLP and the two scalar weights. The $z\!\rightarrow\!x$ stage and the unified baselines consist of LoRA, the state projection and output head, the segment token and the spatial embeddings.}
    \label{tab:training_budget}
    \vspace{0.4em}
    \small
    \begin{tabular}{llrr}
        \toprule
        System & Stage & LoRA $r/\alpha$ & Adaptation params \\
        \midrule
        WBB & Full FA $x\!\rightarrow\!z$ & -- & 1.57M \\
            & Full FA $z\!\rightarrow\!x$ & 16/64 & 2.68M \\
            & Uni-Abs, Uni-Res & 24/96 & 4.00M \\
        \midrule
        DP & Full FA $x\!\rightarrow\!z$ & -- & 1.57M \\
           & Full FA $z\!\rightarrow\!x$ & 16/64 & 1.78M \\
           & Uni-Abs, Uni-Res & 24/96 & 2.67M \\
        \bottomrule
    \end{tabular}
\end{table}

\section{Additional Experimental Results}
\label{app:exp}

\subsection{Co-Generation on WBB and DP}
\begin{figure}[t]
    \centering
    \includegraphics[width=\linewidth]{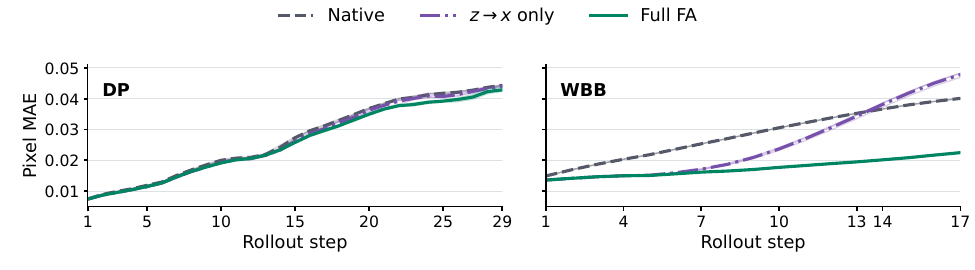}
    \caption{Pixel MAE during autonomous rollout on DP and WBB. The visual predictor receives no analytic states (Native), states from $f_z$ alone ($z\!\rightarrow\!x$ only), or states corrected using the visual history (Full FA). Thin lines show individual seeds and thick lines their means.}
    \label{fig:feedback_both}
\end{figure}

Table~\ref{tab:joint_details} brings together the unified baselines and the directional ablations of Full FA, reporting mean and final-step errors for each. Figure~\ref{fig:feedback_both} shows the per-step pixel error of these ablations.

\begin{table}[t]
    \centering
    \caption{Standard-length unconditional co-generation. Mean and Final denote horizon-mean and final-step errors, respectively. Values are means $\pm$ sample standard deviations across three adaptation seeds.}
    \label{tab:joint_details}
    \medskip
    \small
    \begin{tabular*}{\linewidth}{@{\extracolsep{\fill}}llrrrr@{}}
    \toprule
    & & \multicolumn{2}{c}{State error ($z$)\,$\downarrow$} & \multicolumn{2}{c}{Pixel MAE ($x$) $\times 10^3$\,$\downarrow$} \\
    \cmidrule(lr){3-4}\cmidrule(lr){5-6}
    System & Model & Mean & Final & Mean & Final \\
    \midrule
    \textbf{WBB} & Native & $0.5810\,{\scriptstyle\pm 0.0000}$ & $1.5922\,{\scriptstyle\pm 0.0000}$ & $28.42\,{\scriptstyle\pm 0.01}$ & $40.10\,{\scriptstyle\pm 0.06}$ \\
     & $x\!\rightarrow\!z$ only & $0.0523\,{\scriptstyle\pm 0.0012}$ & $0.1531\,{\scriptstyle\pm 0.0018}$ & $28.42\,{\scriptstyle\pm 0.01}$ & $40.10\,{\scriptstyle\pm 0.06}$ \\
     & $z\!\rightarrow\!x$ only & $0.5810\,{\scriptstyle\pm 0.0000}$ & $1.5922\,{\scriptstyle\pm 0.0000}$ & $25.51\,{\scriptstyle\pm 0.34}$ & $47.80\,{\scriptstyle\pm 0.74}$ \\
    \addlinespace[2pt]
     & Uni-Abs & $0.1871\,{\scriptstyle\pm 0.0096}$ & $0.3319\,{\scriptstyle\pm 0.0109}$ & $18.88\,{\scriptstyle\pm 0.24}$ & $25.62\,{\scriptstyle\pm 0.24}$ \\
     & Uni-Res & $0.1033\,{\scriptstyle\pm 0.0010}$ & $0.2661\,{\scriptstyle\pm 0.0060}$ & $17.70\,{\scriptstyle\pm 0.01}$ & $23.99\,{\scriptstyle\pm 0.07}$ \\
    \addlinespace[2pt]
     & \textbf{Full FA} & $\mathbf{0.0512}\,{\scriptstyle\pm 0.0013}$ & $\mathbf{0.1495}\,{\scriptstyle\pm 0.0019}$ & $\mathbf{17.50}\,{\scriptstyle\pm 0.10}$ & $\mathbf{22.50}\,{\scriptstyle\pm 0.21}$ \\
    \midrule
    \textbf{DP} & Native & $1.272\,{\scriptstyle\pm 0.000}$ & $4.152\,{\scriptstyle\pm 0.000}$ & $27.16\,{\scriptstyle\pm 0.10}$ & $44.34\,{\scriptstyle\pm 0.21}$ \\
     & $x\!\rightarrow\!z$ only & $0.378\,{\scriptstyle\pm 0.021}$ & $1.409\,{\scriptstyle\pm 0.070}$ & $27.16\,{\scriptstyle\pm 0.10}$ & $44.34\,{\scriptstyle\pm 0.21}$ \\
     & $z\!\rightarrow\!x$ only & $1.272\,{\scriptstyle\pm 0.000}$ & $4.152\,{\scriptstyle\pm 0.000}$ & $26.61\,{\scriptstyle\pm 0.12}$ & $44.01\,{\scriptstyle\pm 0.56}$ \\
    \addlinespace[2pt]
     & Uni-Abs & $0.655\,{\scriptstyle\pm 0.010}$ & $1.988\,{\scriptstyle\pm 0.017}$ & $27.21\,{\scriptstyle\pm 0.07}$ & $44.07\,{\scriptstyle\pm 0.25}$ \\
     & Uni-Res & $0.896\,{\scriptstyle\pm 0.017}$ & $3.938\,{\scriptstyle\pm 0.124}$ & $32.63\,{\scriptstyle\pm 0.26}$ & $49.60\,{\scriptstyle\pm 0.10}$ \\
    \addlinespace[2pt]
     & \textbf{Full FA} & $\mathbf{0.353}\,{\scriptstyle\pm 0.031}$ & $\mathbf{1.328}\,{\scriptstyle\pm 0.080}$ & $\mathbf{25.97}\,{\scriptstyle\pm 0.20}$ & $\mathbf{42.89}\,{\scriptstyle\pm 0.84}$ \\
    \bottomrule
    \end{tabular*}
\end{table}

\begin{figure}[t]
    \centering
    \includegraphics[width=\linewidth]{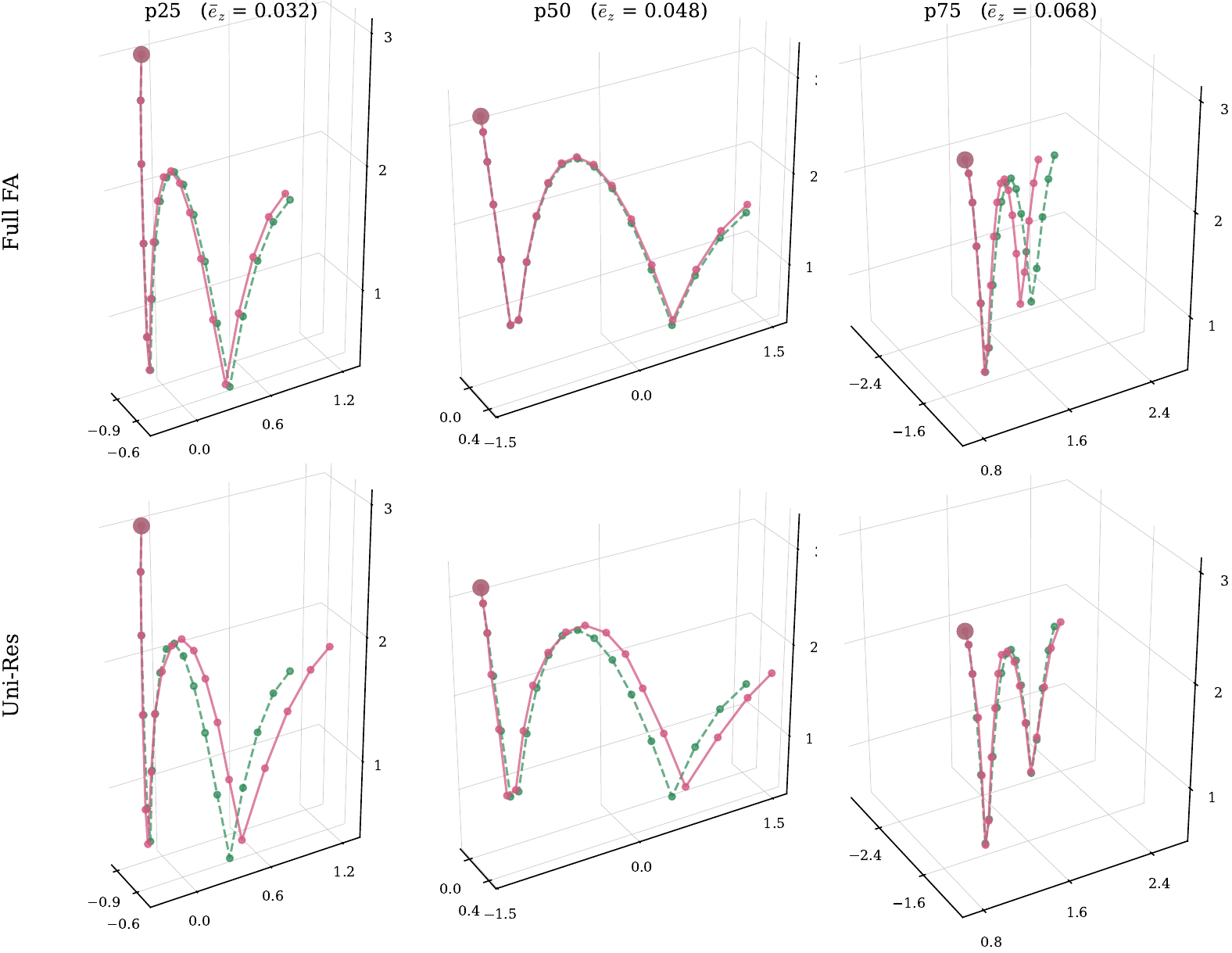}
    \caption{WBB rollouts in 3D position space under unconditional co-generation (three prompted frames, 17 predicted steps, seed 0). Top: Full FA (pink); bottom: Uni-Res (pink); ground truth in green (dashed). Both models start from identical initial conditions, marked by a larger point. Columns are the test sequences at the 25th, 50th and 75th percentile of Full FA's horizon-mean position error $\bar e_z$.}
    \label{fig:wbbtraj}
\end{figure}

\begin{figure}[t]
    \centering
    \includegraphics[width=\linewidth]{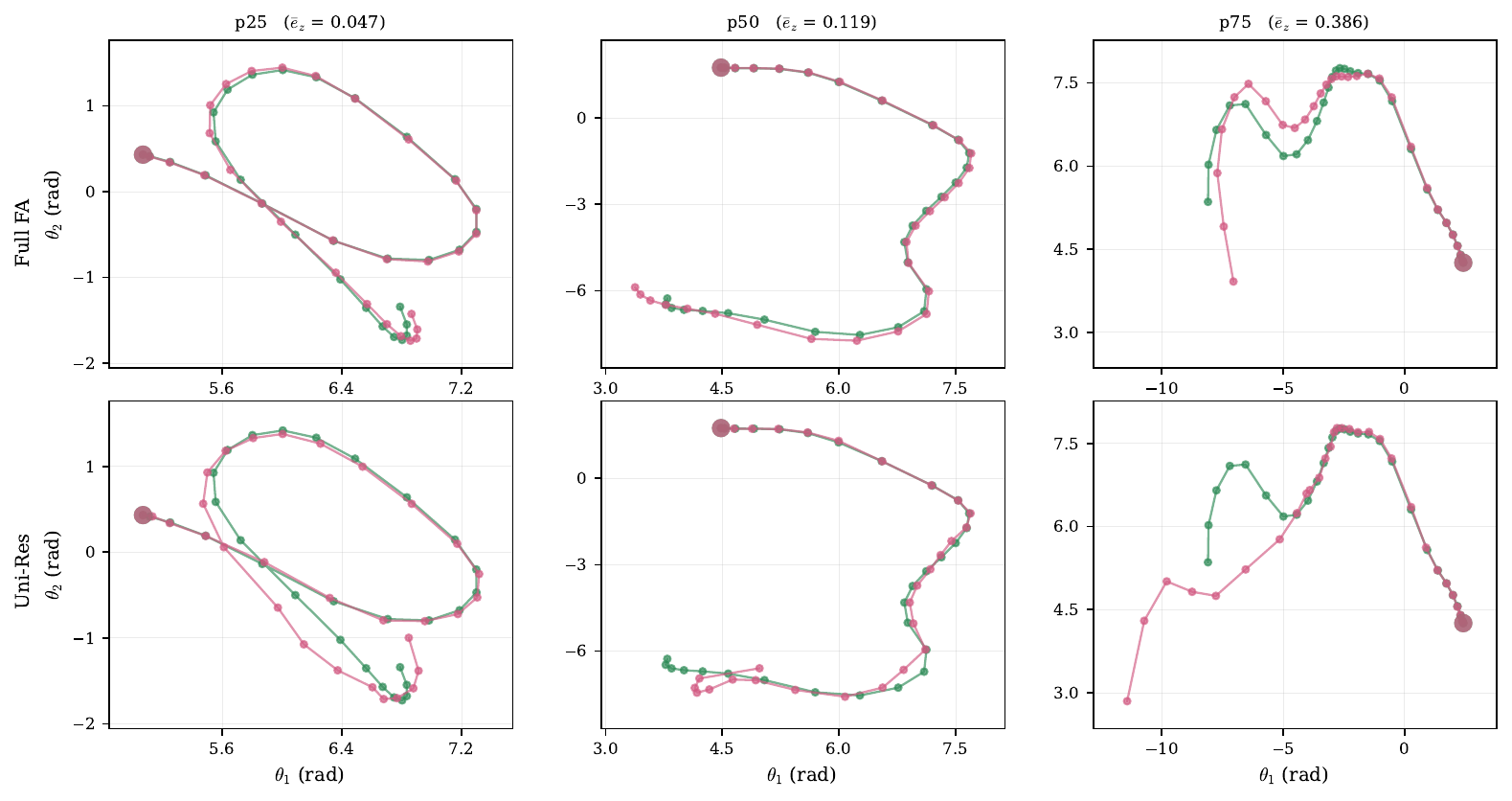}
    \caption{DP rollouts in the space of the two pendulum angles under unconditional co-generation (one prompted frame, 29 predicted steps, seed 0). Top: Full FA (pink); bottom: Uni-Res (pink); ground truth in green. Both models start from identical initial conditions, marked by a larger point. Columns are the test sequences at the 25th, 50th and 75th percentile of Full FA's horizon-mean analytic error $\bar e_z$.}
    \label{fig:dptraj}
\end{figure}

\paragraph{Example rollouts.}
\label{app:qualitative}
Figures~\ref{fig:wbbtraj} and~\ref{fig:dptraj} compare the analytic rollouts of Full FA and Uni-Res (seed 0, test split, the checkpoints of Table~\ref{tab:uncd_corrected}). The three examples per system are the test sequences at the 25th, 50th and 75th percentiles of Full FA's horizon-mean analytic error. On WBB, Full FA follows the ground-truth bounce-and-wind pattern in the 25th- and 50th-percentile examples, whereas Uni-Res bends away from it in the second half of the horizon (horizon-mean position error $0.032$ and $0.048$ for FA versus $0.151$ and $0.136$ for Uni-Res). On DP, Full FA stays on the ground-truth path in the 25th- and 50th-percentile examples and departs only late in the 75th, while Uni-Res diverges earlier and further (horizon-mean analytic error $0.047$, $0.119$, $0.386$ for FA versus $0.084$, $0.207$, $0.667$ for Uni-Res).

\begin{figure}[t]
    \centering
    \includegraphics[width=0.6\linewidth]{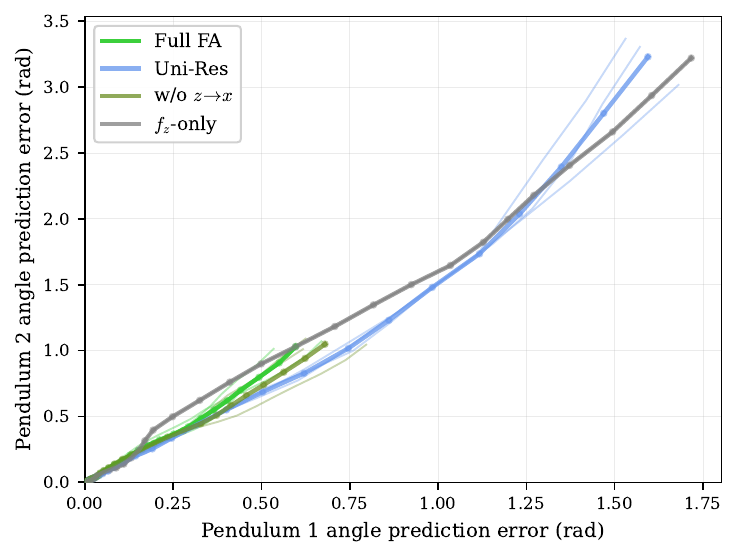}
    \caption{Joint evolution of the prediction errors of the two pendulum angles under unconditional rollout in DP (512 test sequences). Thick curves are three-seed means and thin curves individual seeds (0--2). Full FA suppresses coupled error growth, while unified dynamics (Uni-Res) and the native analytic rollout ($f_z$-only) diverge rapidly in joint error space.}
    \label{fig:dp_joint}
\end{figure}

Figure~\ref{fig:dp_joint} follows the errors of the two pendulum angles jointly, averaged over the 512 test sequences and three seeds. It reports the mean absolute error of each angle, whereas Table~\ref{tab:uncd_corrected} reports the $\ell_2$ norm of both. Full FA stays closest to the origin (final errors $0.60$ and $1.03$ rad), followed by the variant without the $z\!\rightarrow\!x$ adapter ($0.68$ and $1.05$ rad); Uni-Res and the native analytic rollout drift much further ($1.59$/$3.23$ and $1.72$/$3.22$ rad).

\subsection{Length Extrapolation}
\label{app:extrapolation}
\label{app:extrapolation_dp}
\label{sec:extrapolation}
\begin{figure}[t]
    \centering
    \includegraphics[width=\linewidth]{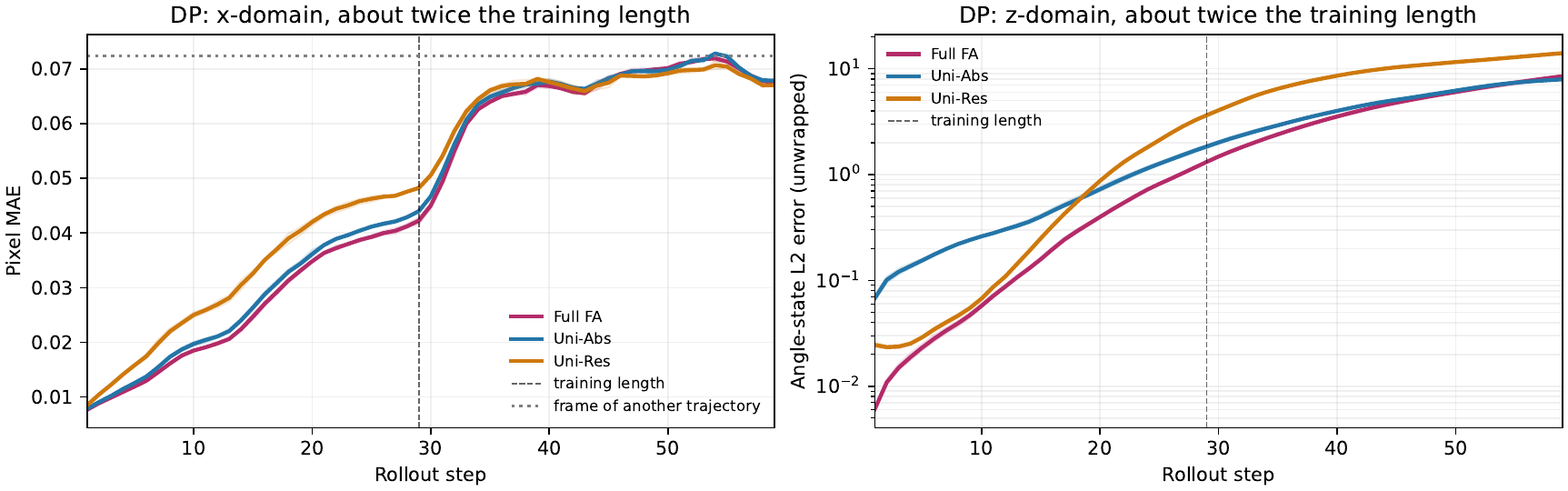}
    \caption{DP rollouts at roughly twice the training length ($1{,}542$ test trajectories). Thin lines show individual seeds and thick lines show seed means; the dashed line marks the training horizon and the dotted line marks the unrelated-trajectory pixel baseline.}
    \label{fig:extrapolation_dp}
    \vspace{-0.6em}
\end{figure}

We evaluate the DP and WBB checkpoints at roughly twice their training horizons (DP: \(H{=}59\); WBB: \(H{=}37\)) on newly generated test sets (Figure~\ref{fig:extrapolation_dp}; Tables~\ref{tab:extrapolation} and~\ref{tab:extrapolation_dp}). The percentages below average over the whole extended rollout, whereas Section~\ref{sec:quant_results} averages only its second half. On WBB, FA has the lowest horizon-mean error in both domains (\(44.0\%\)/\(77.4\%\) below Uni-Abs/Uni-Res in \(z\), and \(6.2\%\)/\(5.8\%\) in \(x\)). On DP, FA again has the lowest horizon-mean error (\(9.4\%\)/\(51.5\%\) in \(z\), \(1.9\%\)/\(6.5\%\) in \(x\)); its \(z\) margin over Uni-Abs (\(0.27\)) is about four times FA's seed standard deviation (\(0.071\)).

\begin{table}[t]
    \centering
    \normalsize
    \caption{Length extrapolation on WBB at about twice the training length (unconditional co-generation; three prompted frames and 37 predictions). Entries are means $\pm$ sample standard deviation ($\mathrm{ddof}=1$) over the three adaptation seeds, evaluated on all 257 groups of a separately generated long-horizon test file, six sequences each, 1{,}542 sequences; these test sequences differ from those of the standard-length table. Full mean covers all predictions; Beyond averages only frames 21--40, beyond the training length. Bold marks the lowest mean per column.}
    \label{tab:extrapolation}
    \vspace{0.4em}
    \scriptsize
    \setlength{\tabcolsep}{2pt}
    \begin{tabular*}{\linewidth}{@{\extracolsep{\fill}}lcccccc@{}}
        \toprule
        & \multicolumn{3}{c}{State error ($z$)\,$\downarrow$} & \multicolumn{3}{c}{Pixel MAE ($x$)\,$\downarrow$} \\
        \cmidrule(lr){2-4}\cmidrule(lr){5-7}
        Model & Final & Full mean & Beyond & Final & Full mean & Beyond \\
        \midrule
        Full FA & $\mathbf{0.9322}\,{\scriptstyle\pm0.0087}$ & $\mathbf{0.2961}\,{\scriptstyle\pm0.0031}$ & $\mathbf{0.5013}\,{\scriptstyle\pm0.0051}$ & $0.0496\,{\scriptstyle\pm0.0005}$ & $\mathbf{0.0279}\,{\scriptstyle\pm0.0002}$ & $\mathbf{0.03559}\,{\scriptstyle\pm0.00022}$ \\
        Uni-Abs & $1.5821\,{\scriptstyle\pm0.0227}$ & $0.5285\,{\scriptstyle\pm0.0091}$ & $0.8239\,{\scriptstyle\pm0.0107}$ & $\mathbf{0.0491}\,{\scriptstyle\pm0.0003}$ & $0.0298\,{\scriptstyle\pm0.0005}$ & $0.03790\,{\scriptstyle\pm0.00059}$ \\
        Uni-Res & $5.0811\,{\scriptstyle\pm0.1450}$ & $1.3130\,{\scriptstyle\pm0.0449}$ & $2.3426\,{\scriptstyle\pm0.0829}$ & $0.0550\,{\scriptstyle\pm0.0011}$ & $0.0297\,{\scriptstyle\pm0.0002}$ & $0.03867\,{\scriptstyle\pm0.00047}$ \\
        \bottomrule
    \end{tabular*}
\end{table}

Two observations indicate that DP rollouts beyond about step 35 exceed the range in which the system can be predicted. First, the pixel error of all three methods rises sharply just after the training length (for FA from $0.042$ at step 29 to $0.064$ at step 35) and then stays between $0.064$ and $0.073$, close to the error of predicting the ground-truth frame of a randomly paired test trajectory ($0.072$; dotted line in Figure~\ref{fig:extrapolation_dp}). The rise begins at the first rotary positions not seen in training, which suggests that the shared perceptual backbone rather than either alignment scheme limits this range. Second, the reference trajectories are themselves sensitive to numerical detail: integrating the same 200 initial states with tolerances of $10^{-10}$ instead of the defaults used to generate the data changes the two angles by $0.25$ rad on average at step 29, $0.50$ rad at step 35 and $1.89$ rad at step 50, and at step 50 the wrapped angles of $41\%$ of these trajectories differ by more than $0.5$ rad. Angle errors are computed on unwrapped angles, as in training, and therefore also count differences in the number of revolutions.

\begin{table}[t]
    \centering
    \normalsize
    \caption{Length extrapolation on DP at about twice the training length (unconditional co-generation; one prompted frame and 59 predictions). Entries are means $\pm$ sample standard deviation ($\mathrm{ddof}=1$) over the three adaptation seeds, evaluated on 1{,}542 newly generated 60-frame trajectories; these test sequences differ from those of the standard-length table. Full mean covers all predictions; Beyond averages only frames 31--60, beyond the training length. Bold marks the lowest mean per column.}
    \label{tab:extrapolation_dp}
    \vspace{0.4em}
    \scriptsize
    \setlength{\tabcolsep}{2pt}
    \begin{tabular*}{\linewidth}{@{\extracolsep{\fill}}lcccccc@{}}
        \toprule
        & \multicolumn{3}{c}{State error ($z$)\,$\downarrow$} & \multicolumn{3}{c}{Pixel MAE ($x$)\,$\downarrow$} \\
        \cmidrule(lr){2-4}\cmidrule(lr){5-7}
        Model & Final & Full mean & Beyond & Final & Full mean & Beyond \\
        \midrule
        Full FA & $8.4930\,{\scriptstyle\pm0.3140}$ & $\mathbf{2.5823}\,{\scriptstyle\pm0.0709}$ & $\mathbf{4.7483}\,{\scriptstyle\pm0.1391}$ & $0.0675\,{\scriptstyle\pm0.0002}$ & $\mathbf{0.0462}\,{\scriptstyle\pm0.0002}$ & $\mathbf{0.06597}\,{\scriptstyle\pm0.00022}$ \\
        Uni-Abs & $\mathbf{7.9440}\,{\scriptstyle\pm0.0725}$ & $2.8516\,{\scriptstyle\pm0.0229}$ & $5.0113\,{\scriptstyle\pm0.0430}$ & $0.0679\,{\scriptstyle\pm0.0001}$ & $0.0471\,{\scriptstyle\pm0.0001}$ & $0.06648\,{\scriptstyle\pm0.00014}$ \\
        Uni-Res & $14.0291\,{\scriptstyle\pm0.3613}$ & $5.3257\,{\scriptstyle\pm0.0524}$ & $9.6705\,{\scriptstyle\pm0.1141}$ & $\mathbf{0.0670}\,{\scriptstyle\pm0.0004}$ & $0.0494\,{\scriptstyle\pm0.0001}$ & $0.06643\,{\scriptstyle\pm0.00012}$ \\
        \bottomrule
    \end{tabular*}
\end{table}

\subsection{Capacity Diagnostic}
\label{app:capacity_diagnostic}
We retrain the models at two higher LoRA ranks (L1 and L2) on DP and WBB, with one seed per cell and $\alpha=4r$. For Full FA we retrain only the $z\!\rightarrow\!x$ adapter ($r=40$ and $88$) and keep the main $x\!\rightarrow\!z$ adapter; the unified baselines use $r=48$ and $96$. On DP, the runs last $30{,}000$ (Full FA), $45{,}000$ (Uni-Abs) and $40{,}000$ (Uni-Res) steps; on WBB, $50{,}000$ steps each. Excluding FA's $x\!\rightarrow\!z$ adapter, the trainable parameters number $4.44$M and $9.75$M for Full FA versus $5.32$M and $10.63$M for each unified baseline on DP, and $6.66$M and $14.62$M versus $7.99$M and $15.95$M on WBB.

\begin{table}[t]
    \centering
    \normalsize
    \caption{Capacity diagnostic: two adapter budget levels (L1, L2), one training seed (0) per cell. The levels use different LoRA ranks for Full FA and for the unified baselines (see the $r/\alpha$ column); the parameters of the first-stage $x\!\rightarrow\!z$ adapter of Full FA are not counted in its rank. Evaluation is unconditional co-generation at the training length: WBB uses the full test split (three prompted frames, 17 predictions), DP uses a 64-trajectory subset (one prompted frame, 29 predictions). Final is the error at the last predicted step, Mean is the mean over predicted steps. Bold marks the lowest value in each column within a level.}
    \label{tab:capacity_diagnostic}
    \vspace{0.4em}
    \scriptsize
    \setlength{\tabcolsep}{4pt}
    \begin{tabular}{llcccc}
        \toprule
        & LoRA $r/\alpha$ & \multicolumn{2}{c}{$x\!\rightarrow\!z$ ($z$-domain error)\,$\downarrow$} & \multicolumn{2}{c}{$z\!\rightarrow\!x$ (pixel MAE)\,$\downarrow$} \\
        \cmidrule(lr){3-4}\cmidrule(lr){5-6}
        Model & & Final & Mean & Final & Mean \\
        \midrule
        \multicolumn{6}{l}{\emph{WBB, level L1 ($H{=}17$)}} \\
        Full FA & 40/160 & $\mathbf{0.1491}$ & $\mathbf{0.05183}$ & $\mathbf{0.02174}$ & $\mathbf{0.01694}$ \\
        Uni-Abs & 48/192 & $0.2951$ & $0.1635$ & $0.02475$ & $0.01843$ \\
        Uni-Res & 48/192 & $0.249$ & $0.09754$ & $0.02367$ & $0.01755$ \\
        \midrule
        \multicolumn{6}{l}{\emph{WBB, level L2 ($H{=}17$)}} \\
        Full FA & 88/352 & $\mathbf{0.1489}$ & $\mathbf{0.05191}$ & $\mathbf{0.02198}$ & $\mathbf{0.01705}$ \\
        Uni-Abs & 96/384 & $0.2778$ & $0.1513$ & $0.02429$ & $0.01813$ \\
        Uni-Res & 96/384 & $0.2496$ & $0.09815$ & $0.02375$ & $0.01757$ \\
        \midrule
        \multicolumn{6}{l}{\emph{DP, level L1 ($H{=}29$)}} \\
        Full FA & 40/160 & $\mathbf{1.876}$ & $\mathbf{0.4912}$ & $0.05271$ & $0.03251$ \\
        Uni-Abs & 48/192 & $1.911$ & $0.6412$ & $\mathbf{0.05053}$ & $\mathbf{0.03152}$ \\
        Uni-Res & 48/192 & $5.803$ & $1.243$ & $0.06034$ & $0.03755$ \\
        \midrule
        \multicolumn{6}{l}{\emph{DP, level L2 ($H{=}29$)}} \\
        Full FA & 88/352 & $\mathbf{1.601}$ & $\mathbf{0.4154}$ & $\mathbf{0.04784}$ & $\mathbf{0.02877}$ \\
        Uni-Abs & 96/384 & $2.354$ & $0.6969$ & $0.05284$ & $0.03131$ \\
        Uni-Res & 96/384 & $5.229$ & $1.089$ & $0.05737$ & $0.03792$ \\
        \bottomrule
    \end{tabular}
\end{table}

Full FA has the lowest mean state error in all four cells, $23\%$ to $68\%$ below Uni-Abs and $47\%$ to $62\%$ below Uni-Res. It has the lowest mean pixel MAE in three cells, $6.0\%$ to $8.1\%$ below Uni-Abs in those. From L1 to L2, Full FA changes little on WBB and improves on DP.

\subsection{Adapter Mechanism Comparison}
\label{app:adapter_mechanism}
We evaluate one WBB checkpoint per design (Table~\ref{tab:adapter_mechanism}). Logit fusion, input fusion and cross-attention train only their adapters. Causal self-attention uses the seed-0 Full FA checkpoint, which also updates the spatial embedding. Training budgets differ across designs, as do the $x\!\rightarrow\!z$ adapters used during co-generation. Supplying true states removes the latter difference. With either predicted or true states, causal self-attention yields the lowest mean pixel MAE, followed by cross-attention, input fusion and logit fusion.

\begin{table}[t]
    \centering
    \normalsize
    \caption{Adapter mechanism on WBB: pixel MAE of the perceptual rollout (three prompted frames, 17 predictions) on a 30-prefix-group subset of the WBB test set (180 sequences); for the self-attention model the horizon mean on this subset differs from its full-test value (Table~\ref{tab:uncd_corrected}) by $+0.1\%$ (co-generation) and $-0.6\%$ (ground-truth $z$), one checkpoint per mechanism. \emph{Co-generation} rolls out both representations from the prompt; \emph{ground-truth $z$} supplies the true analytic states to the $z\!\rightarrow\!x$ adapter, which removes the influence of the $x\!\rightarrow\!z$ adapter. Final is the last predicted step and Mean the mean over predicted steps; bold marks the lowest value per column.}
    \label{tab:adapter_mechanism}
    \vspace{0.4em}
    \scriptsize
    \setlength{\tabcolsep}{3.5pt}
    \begin{tabular}{lllcccc}
        \toprule
        & & & \multicolumn{2}{c}{Co-generation} & \multicolumn{2}{c}{Ground-truth $z$} \\
        \cmidrule(lr){4-5}\cmidrule(lr){6-7}
        $z\!\rightarrow\!x$ adapter & Analytic context enters & Training (steps $\times$ batch) & Final\,$\downarrow$ & Mean\,$\downarrow$ & Final\,$\downarrow$ & Mean\,$\downarrow$ \\
        \midrule
        Logit fusion & output logits & 59.8k $\times$ 32, adapter 52.3M & $0.0392$ & $0.0279$ & $0.0389$ & $0.0278$ \\
        Hidden-state fusion & input embeddings & 119.5k $\times$ 32, adapter 1.8M & $0.0304$ & $0.0228$ & $0.0298$ & $0.0226$ \\
        Cross-attention & every layer, extra attention & 20.0k $\times$ 32, adapter 28.4M & $0.0243$ & $0.0204$ & $0.0231$ & $0.0201$ \\
        Causal self-attention (main) & every layer, shared sequence & 52k $\times$ 64, LoRA $r{=}16$ & $\mathbf{0.0230}$ & $\mathbf{0.0175}$ & $\mathbf{0.0208}$ & $\mathbf{0.0171}$ \\
        \bottomrule
    \end{tabular}
\end{table}

\subsection{Supplied and Generated Histories}
\label{app:conditional}\label{sec:protocols}\label{app:onestep}
In unconditional co-generation, each predictor must generate the history it conditions on. Two evaluations remove this requirement. One-step prediction supplies the true history of both sequences at every step, so errors cannot accumulate. Cross-conditioned generation supplies the true history of the other sequence, while the target sequence still evolves from its own predictions. Table~\ref{tab:history_controls} compares the three evaluations on the same checkpoints and trajectories.

\begin{table}[t]
    \centering
    \caption{Horizon-mean errors as we vary which histories are supplied after the prompt. All rows use the same test sequences and checkpoints as Table~\ref{tab:uncd_corrected}. Bold marks the lowest error per system and row.}
    \label{tab:history_controls}
    \medskip
    \small
    \begin{tabular*}{\linewidth}{@{\extracolsep{\fill}}llrrrrrr@{}}
        \toprule
        & & \multicolumn{3}{c}{WBB} & \multicolumn{3}{c}{DP} \\
        \cmidrule(lr){3-5}\cmidrule(lr){6-8}
        Evaluation & True histories & Uni-Abs & Uni-Res & Full FA & Uni-Abs & Uni-Res & Full FA \\
        \midrule
        \multicolumn{8}{@{}l}{\emph{Video ($x$): pixel MAE $\times 10^3$\,$\downarrow$}} \\
        One-step & Both & $13.86$ & $\mathbf{13.78}$ & $13.86$ & $11.75$ & $14.94$ & $\mathbf{11.26}$ \\
        Conditional & $z$ only & $17.07$ & $\mathbf{16.52}$ & $16.99$ & $27.27$ & $32.64$ & $\mathbf{25.95}$ \\
        Joint & Neither & $18.88$ & $17.70$ & $\mathbf{17.50}$ & $27.21$ & $32.63$ & $\mathbf{25.97}$ \\
        \midrule
        \multicolumn{8}{@{}l}{\emph{State ($z$): $\ell_2$ error\,$\downarrow$}} \\
        One-step & Both & $0.0479$ & $0.0587$ & $\mathbf{0.0012}$ & $0.0735$ & $0.1536$ & $\mathbf{0.0084}$ \\
        Conditional & $x$ only & $0.1716$ & $0.0775$ & $\mathbf{0.0253}$ & $0.3008$ & $0.2799$ & $\mathbf{0.2654}$ \\
        Joint & Neither & $0.1871$ & $0.1033$ & $\mathbf{0.0512}$ & $0.6553$ & $0.8963$ & $\mathbf{0.3530}$ \\
        \bottomrule
    \end{tabular*}
\end{table}

With both histories supplied, FA's state error is $88.6\%$ and $94.5\%$ below Uni-Abs and Uni-Res on DP, and $97.4\%$ and $97.9\%$ on WBB (Table~\ref{tab:onestep}). The video results differ between the systems. On DP, FA's one-step pixel MAE is $4.1\%$ and $24.6\%$ lower, close to its co-generation margins ($4.6\%$ and $20.4\%$). On WBB, the three models are within $0.7\%$ of one another, whereas in co-generation FA's horizon mean is $7.3\%$ and $1.1\%$ below the baselines. FA's video advantage on WBB thus appears only when the states must be generated: replacing true with predicted states raises mean pixel MAE by $7.1\%$ for Uni-Res but only $3.0\%$ for FA. On DP, replacing true with generated video raises mean angle error by $33\%$ for FA, $118\%$ for Uni-Abs and $220\%$ for Uni-Res.

\begin{table}[t]
    \centering
    \normalsize
    \caption{One-step teacher-forced prediction: every predicted step is conditioned on the ground-truth history of both representations, so errors cannot accumulate. Entries are the error averaged over all predicted positions and test sequences (WBB: 6{,}276 sequences, 17 positions; DP: first 512 test trajectories, 29 positions), then mean $\pm$ sample standard deviation ($\mathrm{ddof}=1$) over three adaptation seeds; bold marks the lowest mean per column.}
    \label{tab:onestep}
    \vspace{0.4em}
    \scriptsize
    \setlength{\tabcolsep}{4pt}
    \begin{tabular}{lcccc}
        \toprule
        & \multicolumn{2}{c}{WBB} & \multicolumn{2}{c}{DP} \\
        \cmidrule(lr){2-3}\cmidrule(lr){4-5}
        Model & $z$-domain error\,$\downarrow$ & $x$-domain pixel MAE\,$\downarrow$ & $z$-domain error\,$\downarrow$ & $x$-domain pixel MAE\,$\downarrow$ \\
        \midrule
        Full FA & $\mathbf{0.00124}\,{\scriptstyle\pm0.00035}$ & $0.0139\,{\scriptstyle\pm0.0000046}$ & $\mathbf{0.00840}\,{\scriptstyle\pm0.00044}$ & $\mathbf{0.0113}\,{\scriptstyle\pm0.000028}$ \\
        Uni-Abs & $0.0479\,{\scriptstyle\pm0.0021}$ & $0.0139\,{\scriptstyle\pm0.00000077}$ & $0.0735\,{\scriptstyle\pm0.0036}$ & $0.0118\,{\scriptstyle\pm0.000032}$ \\
        Uni-Res & $0.0587\,{\scriptstyle\pm0.00089}$ & $\mathbf{0.0138}\,{\scriptstyle\pm0.000018}$ & $0.154\,{\scriptstyle\pm0.00091}$ & $0.0149\,{\scriptstyle\pm0.000079}$ \\
        \bottomrule
    \end{tabular}
\end{table}

\begin{figure}[t]
    \centering
    \includegraphics[width=\linewidth]{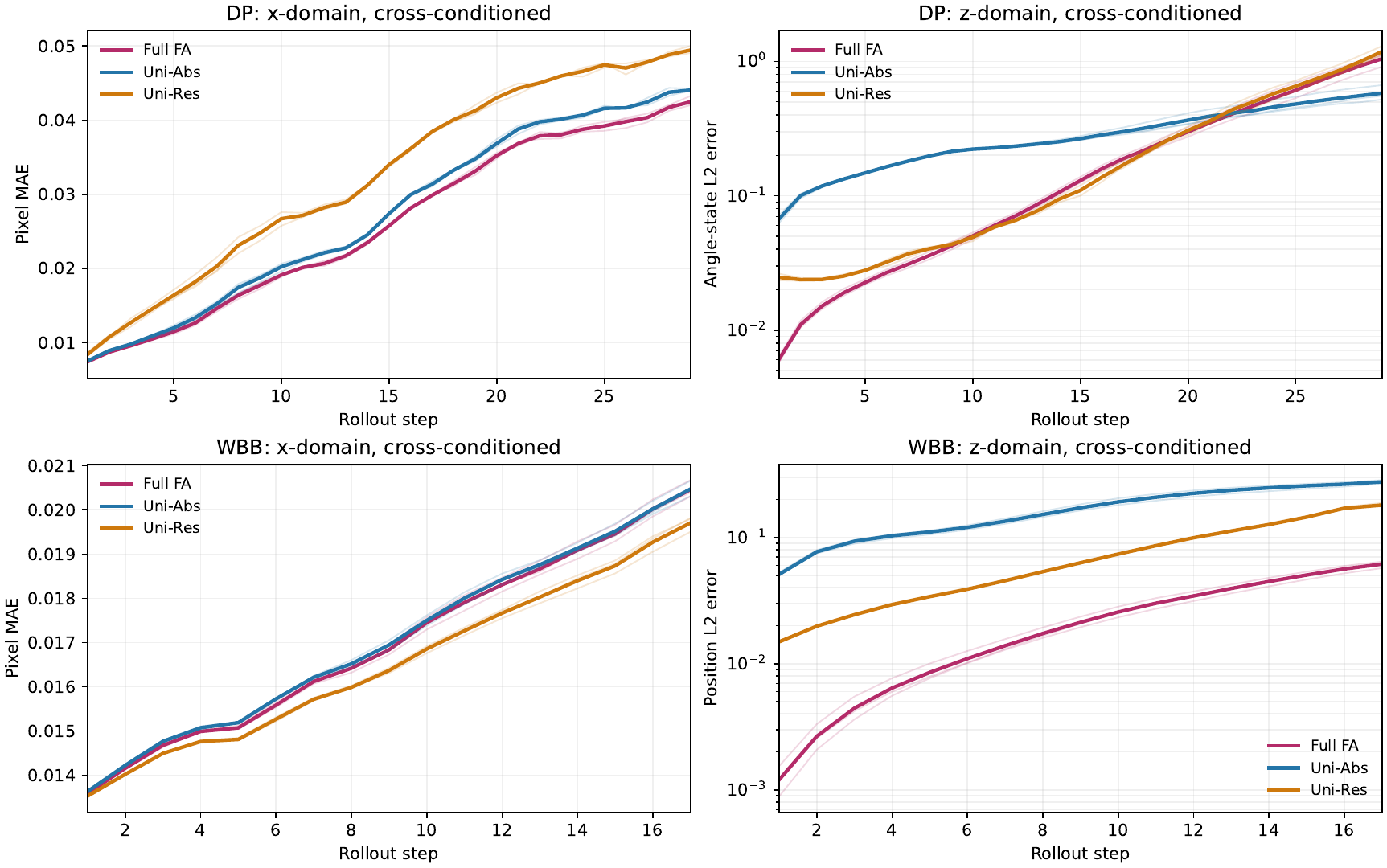}
    \caption{Cross-conditioned prediction for DP (top) and WBB (bottom) in the perceptual ($x$, left; the ground-truth state is supplied) and analytic ($z$, right; the observed video is supplied) domains. Thin curves show individual adaptation seeds and thick curves their mean; the analytic panels use a logarithmic scale. Same test sequences and checkpoints as Table~\ref{tab:conditional}.}
    \label{fig:cond_curves}
\end{figure}

Table~\ref{tab:conditional} and Figure~\ref{fig:cond_curves} give the cross-conditioned results in full. FA has the lowest mean and final-step error in two of the four (system, direction) cells: DP $z\!\rightarrow\!x$ (horizon mean $4.8\%$ below Uni-Abs and $20.5\%$ below Uni-Res) and WBB $x\!\rightarrow\!z$ ($85.3\%$ and $67.4\%$). In DP $x\!\rightarrow\!z$, FA also has the lowest horizon mean ($0.265$ versus $0.280$ for Uni-Res and $0.301$ for Uni-Abs).

\begin{table}[t]
    \centering
    \normalsize
    \caption{Cross-conditioned prediction: the other representation is supplied as ground truth at every step (observed video for $x\!\rightarrow\!z$, ground-truth state for $z\!\rightarrow\!x$), while the predicted representation is rolled out from its own predictions after the prompt. Same protocol and test sequences as the unconditional table (WBB: three prompted frames, 17 predictions, all 1{,}046 test groups, 6{,}276 sequences; DP: one prompted frame, 29 predictions, first 512 test trajectories). Entries are means $\pm$ sample standard deviation ($\mathrm{ddof}=1$) over the three adaptation seeds; bold marks the lowest mean in each column within a system.}
    \label{tab:conditional}
    \vspace{0.4em}
    \scriptsize
    \setlength{\tabcolsep}{4pt}
    \begin{tabular}{llcccc}
        \toprule
        & & \multicolumn{2}{c}{$x\!\rightarrow\!z$ ($z$-domain error)\,$\downarrow$} & \multicolumn{2}{c}{$z\!\rightarrow\!x$ (pixel MAE)\,$\downarrow$} \\
        \cmidrule(lr){3-4}\cmidrule(lr){5-6}
        System & Model & Final step & Horizon mean & Final step & Horizon mean \\
        \midrule
        WBB ($H{=}17$) & Full FA & $\mathbf{0.0615}\,{\scriptstyle\pm0.0039}$ & $\mathbf{0.0253}\,{\scriptstyle\pm0.0021}$ & $0.0205\,{\scriptstyle\pm0.0002}$ & $0.0170\,{\scriptstyle\pm0.0001}$ \\
         & Uni-Abs & $0.2755\,{\scriptstyle\pm0.0090}$ & $0.1716\,{\scriptstyle\pm0.0081}$ & $0.0205\,{\scriptstyle\pm0.0002}$ & $0.0171\,{\scriptstyle\pm0.0001}$ \\
         & Uni-Res & $0.1806\,{\scriptstyle\pm0.0063}$ & $0.0775\,{\scriptstyle\pm0.0011}$ & $\mathbf{0.0197}\,{\scriptstyle\pm0.0002}$ & $\mathbf{0.0165}\,{\scriptstyle\pm0.0001}$ \\
        \midrule
        DP ($H{=}29$) & Full FA & $1.0447\,{\scriptstyle\pm0.1157}$ & $\mathbf{0.2654}\,{\scriptstyle\pm0.0263}$ & $\mathbf{0.0425}\,{\scriptstyle\pm0.0007}$ & $\mathbf{0.0260}\,{\scriptstyle\pm0.0002}$ \\
         & Uni-Abs & $\mathbf{0.5796}\,{\scriptstyle\pm0.0762}$ & $0.3008\,{\scriptstyle\pm0.0238}$ & $0.0440\,{\scriptstyle\pm0.0002}$ & $0.0273\,{\scriptstyle\pm0.0001}$ \\
         & Uni-Res & $1.1815\,{\scriptstyle\pm0.1018}$ & $0.2799\,{\scriptstyle\pm0.0229}$ & $0.0494\,{\scriptstyle\pm0.0005}$ & $0.0326\,{\scriptstyle\pm0.0002}$ \\
        \bottomrule
    \end{tabular}
\end{table}

\paragraph{Do the models use the supplied history?}
For one seed of each model on DP and WBB, changing the supplied history at past positions changes the next-frame prediction, whereas changing it at future positions leaves the prediction unchanged (Table~\ref{tab:condition_probe}). For the DP unified baselines, the $z\!\rightarrow\!x$ perturbation changes the logits substantially but no predicted token at the probed frame, so these models may depend only weakly on the supplied state.

\begin{table}[t]
    \centering
    \normalsize
    \caption{Condition probe on one validation sequence and one seed per model. For the first predicted frame (WBB: frame 3; DP: frame 1), the supplied condition is perturbed at all positions up to and including that frame (images sign-inverted for $x\!\rightarrow\!z$; $+10$ added to every state component for $z\!\rightarrow\!x$), and the maximum absolute change of the prediction is reported. Perturbing only later positions leaves every prediction and logit exactly unchanged. On DP, the unified baselines' predicted image tokens do not change even though their logits do. ``--'': logits not recorded.}
    \label{tab:condition_probe}
    \vspace{0.4em}
    \scriptsize
    \setlength{\tabcolsep}{4pt}
    \begin{tabular}{llcccc}
        \toprule
        & & $x\!\rightarrow\!z$ & \multicolumn{3}{c}{$z\!\rightarrow\!x$} \\
        \cmidrule(lr){3-3}\cmidrule(lr){4-6}
        System & Model & $\Delta$ prediction & $\Delta$ prediction & $\Delta$ logits & Tokens changed \\
        \midrule
        \multirow{3}{*}{WBB} & Full FA & $0.1603$ & $1.9736$ & $15.46$ & $68.8\%$ \\
         & Uni-Abs & $0.1901$ & $1.9370$ & $14.90$ & $68.8\%$ \\
         & Uni-Res & $0.2862$ & $1.9675$ & $15.58$ & $81.2\%$ \\
        \midrule
        \multirow{3}{*}{DP} & Full FA & $0.0127$ & $0.4856$ & -- & -- \\
         & Uni-Abs & $0.7511$ & $0.0000$ & $4.71$ & $0.0\%$ \\
         & Uni-Res & $0.1142$ & $0.0000$ & $1.96$ & $0.0\%$ \\
        \bottomrule
    \end{tabular}
\end{table}

\begin{figure}[t]
    \centering
    \includegraphics[width=\linewidth]{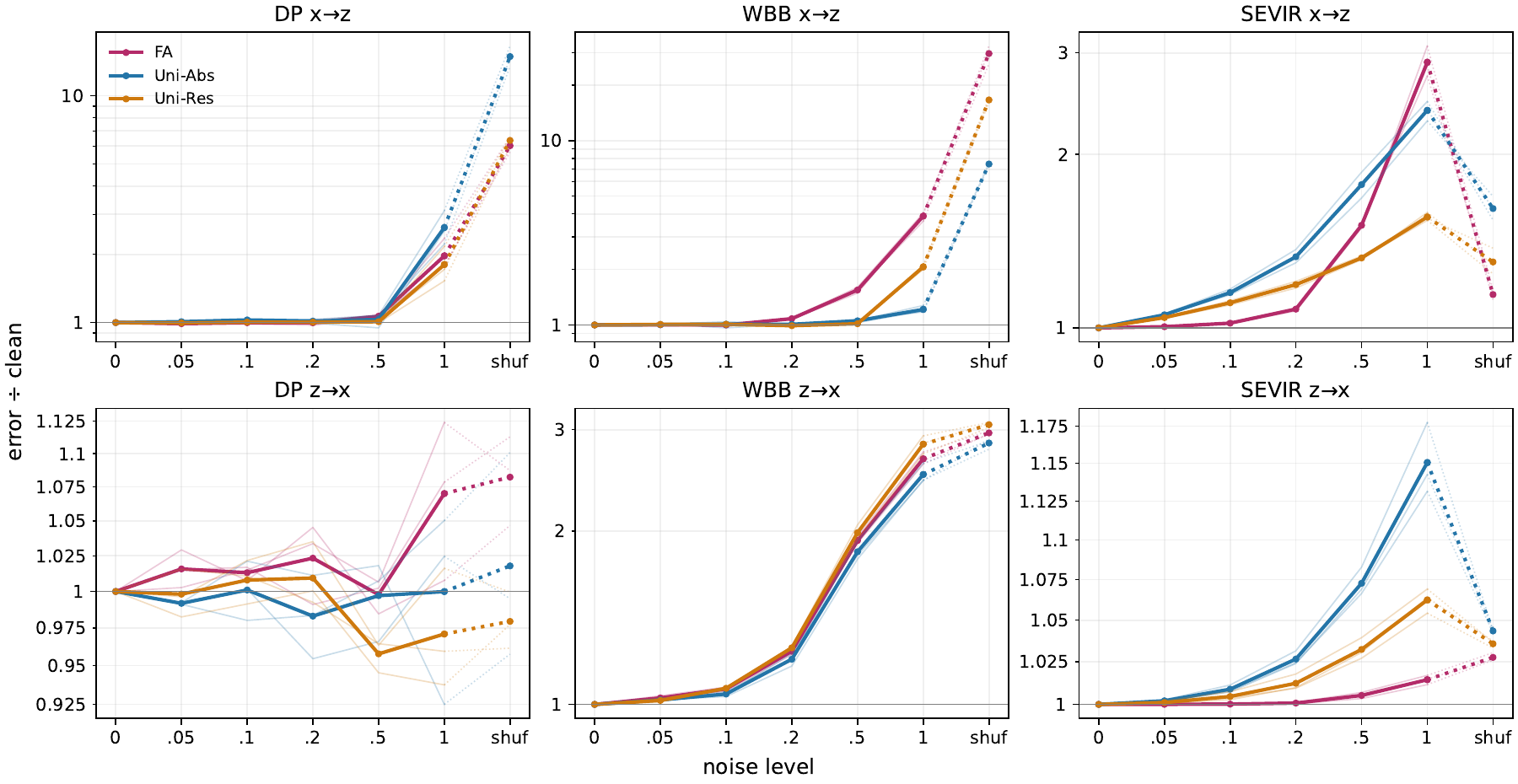}
    \caption{Condition-noise diagnosis. Error under a degraded condition divided by the same model's clean error (log scale), for noise levels $\sigma$ and a shuffled condition (dotted), for DP and WBB (cross-conditioned rollouts, 40 and 240 test sequences, respectively) and SEVIR (one-step prediction at the first offset of each window, 217 validation events). Top: $x\!\rightarrow\!z$ (degraded $x$, error in $z$); bottom: $z\!\rightarrow\!x$ (degraded $z$, error in $x$). Thin lines show seeds 0--2 and thick lines their mean.}
    \label{fig:condition_noise}
\end{figure}

\paragraph{Noise in the supplied history.}
We degrade the supplied history of the frozen models, $c' = c + \sigma\, s_c\, \epsilon$ with $\epsilon\sim\mathcal{N}(0,I)$ and $s_c$ the per-channel standard deviation of the clean history, for $\sigma\in\{0.05,0.1,0.2,0.5,1\}$, or replace it with that of another sequence (\emph{shuf}). All models and seeds receive the same noise. For DP and WBB, we average cross-conditioned error over the horizon on the first 40 test groups (40 DP trajectories and 240 WBB sequences). For SEVIR, we evaluate one-step predictions at the first offset of each of the 31 windows of all 217 validation events. Figure~\ref{fig:condition_noise} reports each model's error relative to its own clean error; because this ratio depends on the clean error, a steeper curve does not indicate a better model.

The dependence on the supplied history varies by system. It is steep in both WBB directions and in SEVIR $x\!\rightarrow\!z$, appears in DP $x\!\rightarrow\!z$ only from $\sigma=0.5$, and is nearly absent in DP $z\!\rightarrow\!x$, where every model stays within $0.96$--$1.08$ of its clean error. In that cell, corrupting or shuffling the state slightly improves the unified baselines: Uni-Res reaches $0.958$ of its clean error at $\sigma=0.5$ and $0.980$ when shuffled, with ratios below one in 12 of 18 seed-level points (10 of 18 for Uni-Abs). FA's error instead rises ($1.07$ at $\sigma=1$, $1.08$ shuffled), and corrupting the history never improves FA beyond seed variation (lowest ratio $0.989$). Together with the probe above, this suggests that the DP unified baselines make little use of the supplied state.

\paragraph{Sensitivity and feedback.}
Sensitivity to the other history does not by itself predict the feedback gains of Section~\ref{sec:ablations} (Table~\ref{tab:sensitivity}). Replacing the supplied states with those of another sequence raises FA's pixel MAE to $2.96$ times its original value on WBB but only $1.08$ times on DP, and replacing the video raises WBB state error $29.7$-fold. Yet restoring $z\!\rightarrow\!x$ reduces WBB state error by only $2.1\%$: the state predictor relies heavily on the video, but even a video generated without state inputs already corrects most of the native error, leaving little for feedback to recover. The off-diagonal terms in \eqref{eq:coupled_recursion} bound sensitivity to the other history; the benefit of feedback also depends on how much a predictor can still improve that history.

\begin{table}[t]
    \centering
    \caption{Sensitivity to the other history and benefit from feedback. \emph{Swap}: error with another sequence's history divided by error with the true history, averaged over seeds (240 WBB sequences, 40 DP trajectories). \emph{Restore}: relative change in horizon-mean error when the outgoing adapter is restored during joint rollout (Table~\ref{tab:direction_ablation}).}
    \label{tab:sensitivity}
    \medskip
    \small
    \begin{tabular*}{\linewidth}{@{\extracolsep{\fill}}lrrrr@{}}
        \toprule
        \multirow{2}{*}[-2.41pt]{System} & \multicolumn{2}{c}{Video error ($x$)} & \multicolumn{2}{c}{State error ($z$)} \\
        \cmidrule(lr){2-3}\cmidrule(lr){4-5}
        & Swap states & Restore $x\!\rightarrow\!z$\,$\downarrow$ & Swap videos & Restore $z\!\rightarrow\!x$\,$\downarrow$ \\
        \midrule
        WBB & $2.96\times$ & $-31.4\%$ & $29.68\times$ & $-2.1\%$ \\
        DP & $1.08\times$ & $-2.4\%$ & $6.03\times$ & $-6.7\%$ \\
        \bottomrule
    \end{tabular*}
\end{table}

\subsection{CLEVRER}
\label{app:clevrer_snapshot}
We evaluate 13-step rollouts from three-frame prompts on 4{,}000 test views of 2{,}000 trajectories, averaging errors over the two views of each trajectory. All methods use the same VQ decoder to generate $120\!\times\!80$ RGB frames.

For each object, the native analytic dynamics advance position $\mathbf p$ and orientation $\boldsymbol\theta$ over the time interval $\Delta t$ between successive frames:
\[
\hat{\mathbf p}_t=\mathbf p_{t-1}+\mathbf v_{t-1}\Delta t,\qquad
\hat{\boldsymbol\theta}_t=\boldsymbol\theta_{t-1}+\boldsymbol\omega_{t-1}\Delta t.
\]
The linear and angular velocities $\mathbf v$ and $\boldsymbol\omega$ remain unchanged, so this prediction ignores collisions. We measure state error on six coordinates per object: planar position and velocity, yaw and yaw rate.

 The $x\!\rightarrow\!z$ adapter forms one query per object from its normalized current state and object mask, attends to the visual tokens of the last three frames, and adds a bounded residual to the constant-velocity step of $f_z$. The $z\!\rightarrow\!x$ adapter adapts the RoFormer with LoRA, as on DP and WBB.

We tuned the FA $z\!\rightarrow\!x$ adapter and retained the original baseline settings. Because we used the test split during exploration, these comparisons are descriptive. We use the same FA checkpoint for both domains at each shared seed. We report all seeds available for all three methods: 0--3 for RGB and 0--2 for the state error.

\begin{table}[t]
    \centering
    \normalsize
    \caption{CLEVRER unconditional co-generation at horizon 13 (endpoint step 16) on $4000$ test views grouped by root parent. Entries are mean $\pm$ sample standard deviation (\(\mathrm{ddof}=1\)) across training seeds. The $x$-domain column is raw-RGB MSE after decoding with the same VQ decoder for every method; the $z$-domain column is the active-object state MSE on the same six state coordinates for every method, before decoding. The native constant-velocity $f_z$ alone reaches $0.29112$.}
    \label{tab:clevrer_two_domain}
    \vspace{0.4em}
    \small
    \setlength{\tabcolsep}{6pt}
    \begin{tabular}{lcc}
        \toprule
        & \shortstack{x-domain: raw-RGB MSE at H13\,$\downarrow$ \\ (shared VQ decoder, seeds 0--3)} & \shortstack{z-domain: active-state MSE at H13\,$\downarrow$ \\ (six state coordinates, seeds 0--2)} \\
        \midrule
        Full FA & $0.001650 \pm 0.000013$ & $0.14592 \pm 0.00077$ \\
        Uni-Abs & $0.001670 \pm 0.000018$ & $0.18167 \pm 0.00814$ \\
        Uni-Res & $0.001668 \pm 0.000023$ & $0.14659 \pm 0.00238$ \\
        \bottomrule
    \end{tabular}
\end{table}

\begin{table}[t]
    \centering
    \normalsize
    \caption{Per-seed paired contrasts on CLEVRER; $\Delta = \mathrm{FA} - \mathrm{baseline}$ and rel.\ \% $= \Delta/\mathrm{baseline}$, so negative values mean lower error for Full FA. (a) Raw-RGB MSE with the shared VQ decoder; (b) active-object state MSE on the six evaluated state coordinates. In the \emph{mean} row, each relative difference is computed from the two seed means.}
    \label{tab:clevrer_paired_contrasts}
    \vspace{0.4em}
    \small
    \setlength{\tabcolsep}{5pt}
    \textbf{(a) x-domain, raw-RGB MSE at H13, shared VQ decoder}\par\vspace{2pt}
    \begin{tabular}{c rr rr}
        \toprule
        & \multicolumn{2}{c}{Full FA $-$ Uni-Abs} & \multicolumn{2}{c}{Full FA $-$ Uni-Res} \\
        \cmidrule(lr){2-3}\cmidrule(lr){4-5}
        Seed & $\Delta$MSE\,$\downarrow$ & rel.\ \%\,$\downarrow$ & $\Delta$MSE\,$\downarrow$ & rel.\ \%\,$\downarrow$ \\
        \midrule
        0 & $+0.0000018$ & $+0.110$ & $+0.0000135$ & $+0.821$ \\
        1 & $-0.0000165$ & $-0.983$ & $-0.0000331$ & $-1.956$ \\
        2 & $-0.0000318$ & $-1.909$ & $-0.0000435$ & $-2.596$ \\
        3 & $-0.0000340$ & $-2.011$ & $-0.0000069$ & $-0.413$ \\
        \midrule
        mean (0--3) & $-0.0000201$ & $-1.204$ & $-0.0000175$ & $-1.050$ \\
        \bottomrule
    \end{tabular}
    \par\vspace{6pt}
    \textbf{(b) z-domain, active-state MSE at H13, six state coordinates}\par\vspace{2pt}
    \begin{tabular}{c rr rr}
        \toprule
        & \multicolumn{2}{c}{Full FA $-$ Uni-Abs} & \multicolumn{2}{c}{Full FA $-$ Uni-Res} \\
        \cmidrule(lr){2-3}\cmidrule(lr){4-5}
        Seed & $\Delta$MSE\,$\downarrow$ & rel.\ \%\,$\downarrow$ & $\Delta$MSE\,$\downarrow$ & rel.\ \%\,$\downarrow$ \\
        \midrule
        0 & $-0.03712$ & $-20.275$ & $+0.00191$ & $+1.326$ \\
        1 & $-0.02777$ & $-16.061$ & $-0.00367$ & $-2.468$ \\
        2 & $-0.04234$ & $-22.401$ & $-0.00023$ & $-0.154$ \\
        \midrule
        mean (0--2) & $-0.03574$ & $-19.675$ & $-0.00066$ & $-0.452$ \\
        \bottomrule
    \end{tabular}
\end{table}

Tables~\ref{tab:clevrer_two_domain} and~\ref{tab:clevrer_paired_contrasts} report aggregate errors and per-seed contrasts. At the final step, FA's state error is below that of Uni-Abs in all three seeds and $0.45\%$ below that of Uni-Res on average. Its final RGB error is $1.20\%$ below Uni-Abs and $1.05\%$ below Uni-Res over seeds 0--3.

\subsection{SEVIR}
\label{app:sevir}
SEVIR pairs two GOES infrared channels (\texttt{ir069}, \texttt{ir107}; $x$) with radar VIL ($z$), both at $192\times192$. We evaluate 12-step (60-minute) closed-loop forecasts on all 217 test events, 31 windows each, for three adaptation seeds. The native $f_x$ is a frozen ConvGRU encoder--decoder over the two infrared channels, with a 192-channel hidden state at $48{\times}48$ and skip connections at $96{\times}96$ and $192{\times}192$. The $z\!\rightarrow\!x$ adapter applies feature-wise linear modulation (FiLM) to its hidden states using the VIL history. The $x\!\rightarrow\!z$ adapter is a convolutional network that reads the infrared history, the VIL history and the advected prediction $f_z(z_{<t})$, combined with $f_z$ as in \eqref{eq:x2z_general}. The unified baselines condition the same frozen $f_x$ on the VIL history through a low-rank FiLM of its hidden states and decode VIL with an additional head; Uni-Res adds $f_z(z_{<t})$ to this output. FA's $1{,}266{,}638$ trainable parameters are split evenly between $x\!\rightarrow\!z$ ($632{,}928$) and $z\!\rightarrow\!x$ ($633{,}710$); each unified baseline has $1{,}266{,}449$.

\begin{figure}[t]
    \centering
    \includegraphics[width=\linewidth]{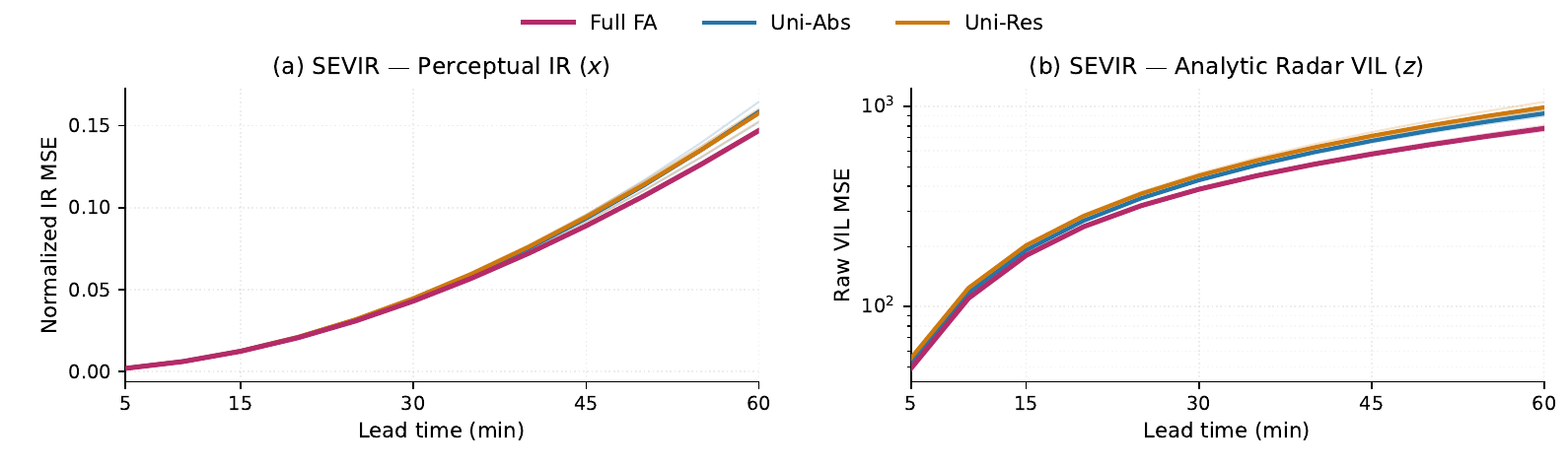}
    \caption{Forecast error at each lead time on the 217 SEVIR test events. Lower is better in both panels. Thin curves show individual adaptation seeds and thick curves their means.}
    \label{fig:sevir_closed_loop}
\end{figure}

\paragraph{Native analytic transition \(f_z\).} On SEVIR, \(f_z\) is the standard radar extrapolation nowcast, implemented with pySTEPS~\citep{pulkkinen2019pysteps} and containing no learned parameters. At each step, a dense motion field is estimated from the three most recent VIL frames with Variational Echo Tracking (VET;~\citealp{laroche1995vet,germann2002scale}),
\begin{equation}
u_t=\mathrm{VET}\big(z_{t-3},z_{t-2},z_{t-1}\big),\qquad u_t(p)\in\mathbb{R}^2\ \text{(pixels per step)},
\end{equation}
which minimizes the mismatch between consecutive frames after advection plus a smoothness penalty on \(u\). The last frame is then advected one step by semi-Lagrangian backward sampling with bilinear interpolation,
\begin{equation}
f_z(z_{<t})(p)=z_{t-1}\big(p-u_t(p)\big),
\end{equation}
with out-of-domain samples taking the nearest border value. The motion is re-estimated at every step from the three most recent frames, which in closed loop include the model's own predictions; during teacher-forced training, \(u_t\) is computed from ground-truth frames and cached offline. Because \(f_z\) only transports intensity, storm growth and decay are left entirely to the learned components.

We chose VET over pySTEPS ANVIL on validation: ANVIL reduces the one-step error of $f_z$ alone by $12.6\%$ but degrades closed-loop error for both learned models (FA $426.3$ vs.\ $384.3$; Uni-Res $605.5$ vs.\ $469.1$ on 60 validation events). All model and recipe choices were made on validation. Before the final comparison, we evaluated an earlier set of models on the test split; after it, we evaluated the frozen $f_x$ alone on the same test events (Table~\ref{tab:stress_tests}).

\paragraph{Radar correction.}
With the satellite predictor and its radar-to-satellite adapter fixed, an $x\!\rightarrow\!z$ adapter that reads only the infrared images reduces the mean test radar MSE of advection from $625.9$ to $509.9$. The general adapter of \eqref{eq:x2z_general}, which also reads the radar history and the advected field, reduces it to $414.6$. The infrared-only adapter has $861{,}067$ trainable parameters ($1.49$M in total) and is not parameter-matched to the unified baselines; the general adapter has $632{,}928$ ($1.27$M in total).

\paragraph{Directional ablations.}
To isolate each direction, we disable one adapter at a time in the Full FA checkpoints without retraining, on the first 60 validation events by event ID. The predictor whose adapter is disabled advances on its own generated history. Both rollouts start from the same prompt, so the first prediction of the branch whose adapter remains active is identical to that of Full FA; later differences in that branch arise only through the history it receives from the other process. Because these events were also used for model selection, the ablation is a diagnostic, not a test comparison.

\begin{figure}[t]
    \centering
    \includegraphics[width=\linewidth]{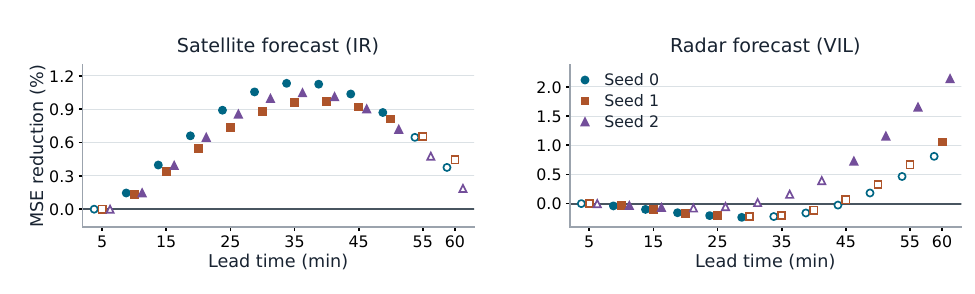}
    \caption{Feedback on SEVIR. Percentage reduction in MSE from one-way prediction to Full FA. Negative values favor one-way prediction. Filled markers indicate that the pointwise $95\%$ paired bootstrap interval for the difference excludes zero in either direction. The three seeds share the same native predictors and 60 validation events. The first step is identical by construction.}
    \label{fig:sevir_feedback}
    \vspace{-0.8em}
\end{figure}

\begin{table}[t]
    \centering
    \normalsize
    \caption{Directional ablations on 60 SEVIR validation events. For infrared (IR) prediction, the one-way model retains only $z\!\rightarrow\!x$; for radar (VIL) prediction, it retains only $x\!\rightarrow\!z$. We report normalized IR MSE multiplied by $10^3$ and raw VIL MSE. Intervals are for $\Delta=\mathrm{Full}-\mathrm{One\mbox{-}way}$ in the displayed units. Relative changes are $100\Delta/\mathrm{One\mbox{-}way}$; negative values favor Full FA.}
    \label{tab:sevir_direction}
    \vspace{0.4em}
    \scriptsize
    \setlength{\tabcolsep}{3pt}
    \begin{tabular}{lcrrrcrrrc}
        \toprule
        & & \multicolumn{4}{c}{12-step mean} & \multicolumn{4}{c}{60 minutes} \\
        \cmidrule(lr){3-6}\cmidrule(lr){7-10}
        Target & Seed & One-way\,$\downarrow$ & Full\,$\downarrow$ & Rel.\ \%\,$\downarrow$ & 95\% CI for $\Delta$ & One-way\,$\downarrow$ & Full\,$\downarrow$ & Rel.\ \%\,$\downarrow$ & 95\% CI for $\Delta$ \\
        \midrule
        IR ($\times 10^3$) & 0 & 63.512 & 63.013 & $-0.78$ & $[-0.924, -0.099]$ & 157.920 & 157.327 & $-0.38$ & $[-1.983, 0.795]$ \\
         & 1 & 64.579 & 64.110 & $-0.73$ & $[-0.843, -0.121]$ & 160.930 & 160.215 & $-0.44$ & $[-1.963, 0.478]$ \\
         & 2 & 64.328 & 63.909 & $-0.65$ & $[-0.767, -0.100]$ & 160.715 & 160.416 & $-0.19$ & $[-1.362, 0.719]$ \\
        \midrule
        VIL & 0 & 382.64 & 382.13 & $-0.13$ & $[-2.03, 1.23]$ & 713.09 & 707.31 & $-0.81$ & $[-11.56, 0.37]$ \\
         & 1 & 380.69 & 379.78 & $-0.24$ & $[-2.70, 0.97]$ & 722.36 & 714.74 & $-1.05$ & $[-14.70, -0.30]$ \\
         & 2 & 394.26 & 390.85 & $-0.86$ & $[-5.18, -1.62]$ & 753.28 & 737.16 & $-2.14$ & $[-22.86, -9.43]$ \\
        \bottomrule
    \end{tabular}
\end{table}

For each seed, we average errors over the 31 windows of each event and resample the 60 paired events 2{,}000 times to obtain percentile intervals (Table~\ref{tab:sevir_direction}). Restoring $x\!\rightarrow\!z$ lowers the 12-step mean infrared error in all three seeds, with all three intervals below zero. The relative reduction peaks at 35--40 minutes, and at 60 minutes all three intervals include zero (Figure~\ref{fig:sevir_feedback}). Restoring $z\!\rightarrow\!x$ slightly raises the point estimate of VIL error at 10--25 minutes and lowers it at 60 minutes in all three seeds. At 60 minutes, two of the three intervals exclude zero; for the 12-step mean, two of the three include zero.

\begin{figure}[p]
    \centering
    \includegraphics[width=\linewidth]{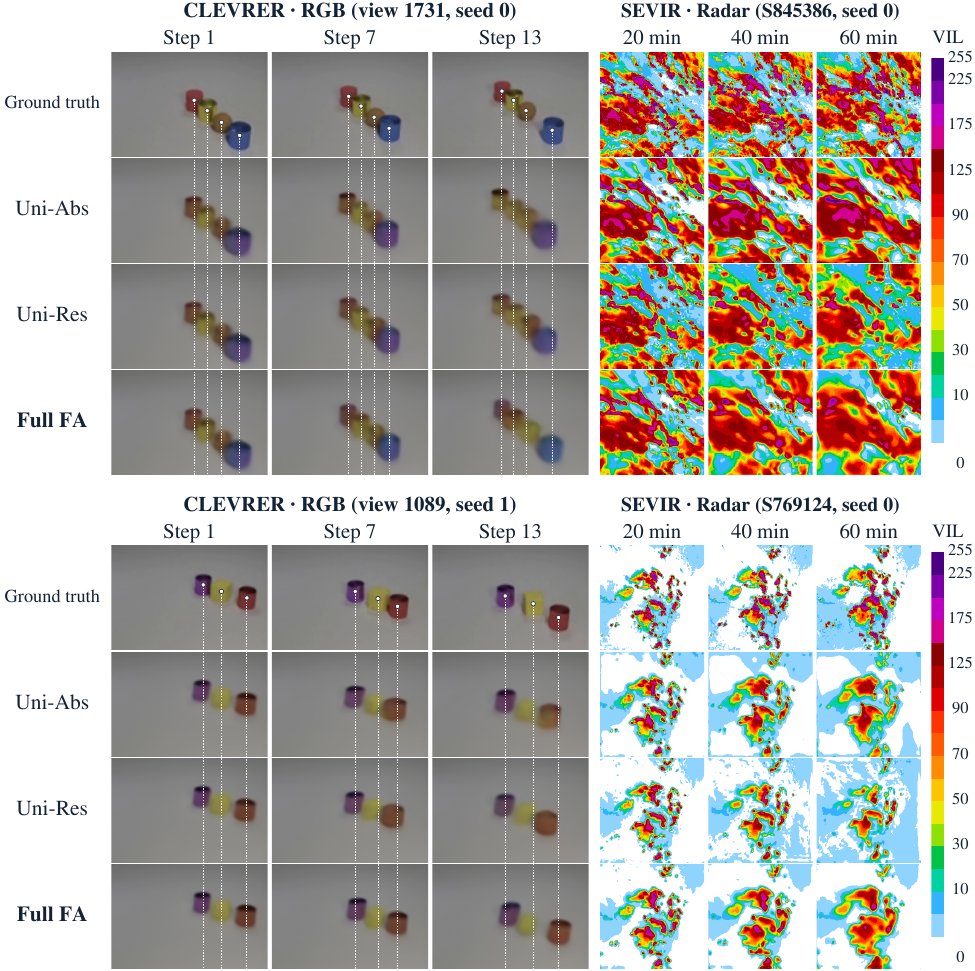}
    \caption{Additional rollouts on CLEVRER (test) and SEVIR (validation), using the same models and scales as in Figure~\ref{fig:stress_rollouts}. The dashed lines mark the horizontal positions of the ground-truth object centers. In both examples, the unified models place the rightmost cylinder too far to the left at step 13, while FA places it closer to its observed position. The radar maps show the evolution of two storms at 20-minute intervals.}
    \label{fig:additional_stress}
\end{figure}

\clearpage
\section{Details of the Theoretical Perspective}
\label{app:fa_theory}

\subsection{Prediction from one or both histories}
Fix a time $t$ and write $H=(x_{<t},z_{<t})$ for the joint history. Assume finite second moments and a training sample $\mathcal D$ independent of $(H,z_t)$. For a learned predictor, write $\hat z_t^0=f_{z,\mathcal D}(z_{<t})$ and $\bar z_t^0=\mathbb E_{\mathcal D}[f_{z,\mathcal D}(z_{<t})]$, holding $z_{<t}$ fixed. A fixed rule is the special case in which $f_z$ does not depend on $\mathcal D$. We can write the prediction residual as
\[
\begin{aligned}
z_t-\hat z_t^0
    &= \big(z_t-m_z^\star(H)\big)+\big(m_z^\star(H)-m_z^\star(z_{<t})\big)\\
    &\quad+\big(m_z^\star(z_{<t})-\bar z_t^0\big)+\big(\bar z_t^0-\hat z_t^0\big).
\end{aligned}
\]
The four terms are pairwise orthogonal in $L^2$. The first has mean zero conditional on $H$, the second has mean zero conditional on $z_{<t}$, and the last has mean zero over training samples for each fixed evaluation example. Taking squared norms gives \eqref{eq:error_profile}. In particular,
\[
    \mathbb E\|z_t-m_z^\star(z_{<t})\|_2^2-\mathbb E\|z_t-m_z^\star(H)\|_2^2
      =\mathbb E\|m_z^\star(H)-m_z^\star(z_{<t})\|_2^2.
\]
Thus the value of the perceptual history for optimal squared-error prediction depends on whether it changes the conditional mean. For fixed $f_z$, the conditional mean of the residual $r=z_t-\hat z_t^0$ given $H$ minimizes $\mathbb E\|r-d(H)\|_2^2$ over square-integrable corrections. Adding and subtracting $m_z^\star(z_{<t})$ gives \eqref{eq:optimal_correction}. This ideal correction provides a reference for the actual change in prediction,
\begin{equation}
    d=\mathcal A_{x\to z}[f_z](z_{<t},x_{<t})-\hat z_t^0.
    \label{eq:fa_residual_view}
\end{equation}
The change is measured in the output space and need not be implemented as an additive output layer. Expanding the square gives the reduction in risk:
\begin{equation}
    \mathbb E\|r\|_2^2-\mathbb E\|r-d\|_2^2
    =2\mathbb E\langle r,d\rangle-\mathbb E\|d\|_2^2.
    \label{eq:correction_gain}
\end{equation}
Different error profiles alone do not ensure a gain. Even a correction in the right direction can overshoot.

\subsection{Constraints imposed by a shared predictor}
\label{app:shared_dynamics_mismatch}
\label{prop:shared_dynamics_mismatch}
\paragraph{Shared features.}
Let $m^\star(H)=(m_x^\star(H)^\top,m_z^\star(H)^\top)^\top$ stack the optimal predictions of $x_t$ and $z_t$ given $H$. For a residual predictor, replace the second conditional mean by $m_z^\star(H)-f_z(z_{<t})$. For $i\in\{x,z\}$, let $V_i$ be the span in $L^2(P_H)$ of the scalar coordinate functions of $m_i^\star$. Then $r_i=\dim V_i$ and $r=\dim(V_x+V_z)$. A shared feature vector with linear readouts must span both spaces to represent both conditional means exactly.

More generally, let $\lambda_1\geq\dots\geq\lambda_r>0$ be the nonzero eigenvalues of $C=\mathbb E[m^\star(H)m^\star(H)^\top]$. The least excess squared error over the joint Bayes risk, with $D$ freely chosen square-integrable features and a linear readout $W$, is
\begin{equation}
    \Delta_D=\inf_{\phi,W}\mathbb E\|m^\star(H)-W\phi(H)\|_2^2
             =\sum_{j=D+1}^{r}\lambda_j,\qquad \phi(H)\in\mathbb R^D.
    \label{eq:shared_subspace_gap}
\end{equation}
Indeed, every prediction lies in the column space of $W$. For any such subspace $U$, projection of $m^\star(H)$ onto $U$ attains the least error, $\operatorname{tr}(C)-\operatorname{tr}(P_U C)$, by taking the features to be its coordinates in an orthonormal basis of $U$. The leading $D$ eigenvectors maximize the captured second moment, up to the rank $r$ of $C$. A separate pair of linear readouts can attain zero approximation error if each has its own features spanning $V_i$. This comparison concerns a shared bottleneck, not an advantage at every parameter budget.

\paragraph{An example.}
\label{app:fa_no_shared_mismatch}
\label{prop:fa_no_shared_mismatch}
Suppose the two conditional means are $aS_1$ and $bS_2$, where $S_1,S_2$ are orthonormal functions of the history and $a,b\ne 0$. The smallest approximation error with a single shared feature is $\min(a^2,b^2)$. If the native analytic prediction is $cS_2$, the residual target has conditional mean $(b-c)S_2$ and the gap becomes $\min(a^2,(b-c)^2)$. The residual can be arbitrarily small and still require a second feature. A predictor that already supplies $aS_1$ can instead be retained while a separate correction supplies $(b-c)S_2$, provided the correction has access to $S_2$.

\paragraph{Shared regularization.}
Let $R_i(\lambda)$ be the excess risk of fitting target $i$ at regularization strength $\lambda$, with all other choices fixed. On a common range $\Lambda$ where the minima are attained, the cost of using the same strength for both targets is
\[
    \min_{\lambda\in\Lambda}\!\left[R_x(\lambda)+R_z(\lambda)\right]
    -\min_{\lambda_x\in\Lambda}R_x(\lambda_x)
    -\min_{\lambda_z\in\Lambda}R_z(\lambda_z)\geq 0.
\]
Equality holds precisely when the two risks have a common minimizer. For example, suppose $Y_i=b_i S+\xi_i$ with zero-mean independent noise of variance $\sigma_i^2$ and a fixed design with $\sum_{j=1}^n S_j^2=n$. Ridge regression with mean squared loss and penalty $\lambda b^2$ yields $\hat b_i=\sum_j S_j Y_{i,j}/[n(1+\lambda)]$. For a fresh input with unit second moment, the expected excess risk is $(\lambda^2 b_i^2+\sigma_i^2/n)/(1+\lambda)^2$. For nonzero $b_i$ the optimal nonnegative strength is $\sigma_i^2/(nb_i^2)$, so even identical features may call for different amounts of regularization.

\subsection{Propagation of errors during rollout}
\label{app:rollout_details}
Write $H_{x,t}=x_{\le t}$ and $H_{z,t}=z_{\le t}$ for the true histories through step $t$, and $\hat H_{x,t}$ and $\hat H_{z,t}$ for the histories generated from the same prompt. Let $F_x$ and $F_z$ denote the adapted predictors in \eqref{eq:fa_coupled}, with both written as functions of the joint history in $(x,z)$ order and with decoding fixed. Let $e_{i,t}$ be the maximum discrepancy between corresponding entries up to $t$, measured in a norm on the space of that stream. For example, $\eta_{x,t+1}=\|F_x(H_{x,t},H_{z,t})-x_{t+1}\|$, and similarly for $z$. Suppose that along the histories compared,
\[
    \|F_i(\hat H_{x,t},\hat H_{z,t})-F_i(H_{x,t},H_{z,t})\|
       \leq L_{ix}e_{x,t}+L_{iz}e_{z,t}
\]
with nonnegative constants. Taking $L_{ii}\geq 1$ to account for retaining past entries, the triangle inequality gives \eqref{eq:coupled_recursion}. This is a sensitivity assumption on the prediction rule, not a consequence of differentiability of any particular network.

Write $A=(L_{ij})$, $\mathbf e_t=(e_{x,t},e_{z,t})^\top$ and $\boldsymbol\eta_t=(\eta_{x,t},\eta_{z,t})^\top$. The prompt is exact, so $\mathbf e_P=0$. Since multiplication by $A$ preserves componentwise inequalities, iteration gives
\begin{equation}
    \mathbf e_t\leq\sum_{k=P+1}^{t}A^{t-k}\boldsymbol\eta_k.
    \label{eq:coupled_gronwall}
\end{equation}
With only $z\!\rightarrow\!x$ active, $L_{zx}=0$. Unrolling the $z$ recursion first and substituting it into the $x$ recursion yields
\begin{equation}
    e_{x,t}\leq
    \sum_{k=P+1}^{t}L_{xx}^{t-k}\eta_{x,k}
    +L_{xz}\sum_{k=P+1}^{t-1}L_{xx}^{t-1-k}
       \sum_{j=P+1}^{k}L_{zz}^{k-j}\eta_{z,j}.
    \label{eq:oneway_pollution}
\end{equation}
The second term collects paths that first propagate within $z$, cross to $x$ once, and then propagate within $x$. Restoring the reverse path changes the prediction rule for $z$, so both its local error and its sensitivity to past predictions can change. The bounds alone do not order the two rollouts.

\end{document}